\documentclass{article}
\usepackage{hyperref}

\usepackage[preprint]{styles/icml2027}
\usepackage{graphicx}
\usepackage{booktabs}
\usepackage{amssymb}
\usepackage{enumitem}
\usepackage{placeins}
\usepackage{algorithm}
\usepackage{styles/algorithmic}
\usepackage{multirow}
\usepackage{pifont}
\usepackage{colortbl}
\usepackage{mathtools}
\usepackage{amsmath,amsfonts,bm}
\newcommand{\cmark}{\ding{52}}
\newcommand{\xmark}{\ding{56}}
\newcommand{\typefont}{\fontsize{7}{7}\selectfont}
\newcommand{\verticaltype}[2]{\rotatebox{90}{{\typefont\shortstack{#1\\[-1pt]#2}}}}
\usepackage{etoolbox}
\hypersetup{pdfsubject={Preprint}}
\icmltitlerunning{CacheFlow: Unifying Step Distillation and Feature Caching for Few-Step Generation}
\begin{document}
\twocolumn[
\icmltitle{CacheFlow: Unifying Step Distillation and Feature Caching for Few-Step Generation}
\icmlsetsymbol{equal}{*}
\icmlsetsymbol{corresponding}{\ensuremath{\dagger}}
\begin{icmlauthorlist}
\icmlauthor{Jinshan Liu}{xjtu,equal}
\icmlauthor{Zhuofan Xia}{jd,equal}
\icmlauthor{Chang Zou}{sjtu}
\icmlauthor{Haoran Qin}{sdu}\\
\icmlauthor{Yipeng Sun}{jd,corresponding}
\icmlauthor{Simiu Gu}{jd}
\icmlauthor{Zheng Li}{jd}
\end{icmlauthorlist}
\icmlaffiliation{xjtu}{Xi'an Jiaotong University}
\icmlaffiliation{jd}{JD.com, Inc.}
\icmlaffiliation{sjtu}{Shanghai Jiao Tong University}
\icmlaffiliation{sdu}{Shandong University}
\icmlcorrespondingauthor{Yipeng Sun}{}
\vskip 0.3in
]
\makeatletter
\gdef\icmlcorrespondingauthor@text{Yipeng Sun}
\renewcommand{\Notice@String}{}
\patchcmd{\printAffiliationsAndNotice}{\par\ \\ \Notice@String}{}{}{\PackageError{CacheFlow}{Could not remove the empty preprint notice line}{}}
\makeatother
\printAffiliationsAndNotice{\icmlEqualContribution $\dagger$Corresponding author.}
\begin{abstract}
Step distillation and feature caching accelerate diffusion models by reducing sampling steps and per-step computation, respectively. Under extreme acceleration, distillation struggles to approximate teacher trajectories, sacrificing semantic fidelity and fine details; training-free feature caching degrades on the resulting sparse trajectories, amplifying error propagation when combined with distillation.
We introduce \textit{CacheFlow}, which addresses extreme few-step acceleration from a frequency-aware perspective. We identify asynchronous frequency evolution as the primary source of quality degradation: low-frequency semantics stabilize rapidly, while high-frequency details suffer trajectory collapse and cross-step distortion.
We therefore propose frequency-aware policy distillation to provide adaptive multi-band supervision for faithful trajectory approximation and detail preservation. A lightweight, learnable cache policy captures rapid cross-step feature dynamics, overcoming rigid extrapolation in sparse regimes. Jointly optimizing the few-step student and cache policy suppresses caching errors.
Experiments on widely used image generation models demonstrate better visual quality across text-to-image generation and image editing with 1.20--1.27$\!\times\!$ faster inference than state-of-the-art ArcFlow. Code will be released. 
\end{abstract}

\section{Introduction}

Recent years have witnessed diffusion models~\citep{sohl2015deep,ho2020DDPM,rombach2022SD,Huang_2026_CVPR,dai2026enhancing,guo2026hilbert} emerging as the foundational paradigm for both visual generation and video synthesis~\citep{ma2024followpose,ma2025followyourmotion,ma2025controllable,ma2026deco,ma2026pixelgen,liu2026mavin,liu2026oxygentryon,yan2026cinecoder,yan2026egogenesis,wang2026subjectanchor,wang2026liveact,wang2026sax,wang2026mosa,wang2025mv,li2026tryonreward,li2026preservereward,xue2026layereditor,xue2025retouchgpt,xue2024vretoucher,wen2024retouchformer,zhang2026mira,kang2026drill}. Along the path of scaling up Diffusion Transformers (DiTs)~\citep{peebles2023dit,flux2024,wu2025qwenimagetechnicalreport}, the visual fidelity and prompt-following capabilities of DiTs have made remarkable progress. However, their iterative denoising nature incurs substantial computational overhead, posing a severe bottleneck for interactive and latency-sensitive deployments~\citep{liu2026streamavbench}. To improve inference efficiency, existing acceleration efforts primarily branch into two orthogonal directions: the training-based step distillation~\citep{consistencymodels,yin2024onestep,piflow} to minimize the number of function evaluations (NFEs), and the training-free feature caching~\citep{ma2024deepcache,liu2024timestep,liu2025reusingforecastingacceleratingdiffusion} to reduce the computational cost per evaluation. Both acceleration paradigms have achieved notable progress when deployed independently on current DiT models.

\begin{figure*}[!t]
    \centering

    \includegraphics[width=\textwidth,pagebox=cropbox]{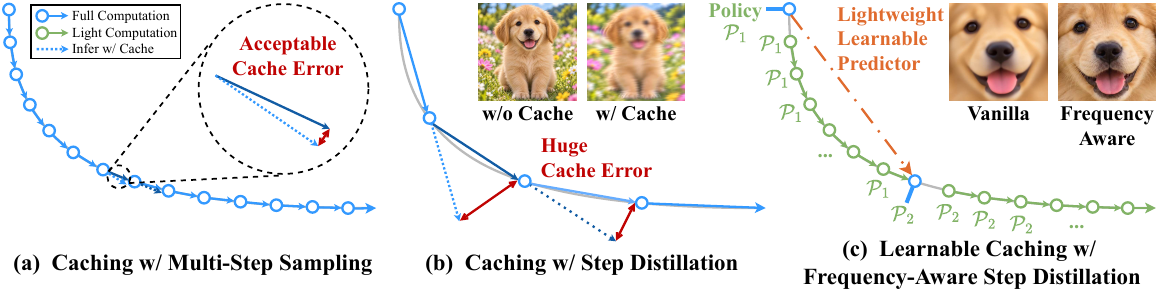}
    \vspace{-15pt}
    \caption{\textbf{Feature caching under multi-step and distilled sampling.} (a) Dense trajectories enable accurate prediction from nearby features. (b) Step distillation sparsifies the trajectory, producing substantial errors when conventional caching is directly applied. (c) CacheFlow jointly trains frequency-aware distillation and a lightweight cache predictor for reliable few-step generation.}
    \label{fig:intro}
    \vspace{-15pt}

\end{figure*}

Despite their individual merits, pushing either paradigm toward extreme acceleration reveals fundamental boundaries. Existing step-distillation methods~\citep{salimans2022progressive,meng2022on,consistencymodels,yin2024onestep,yin2024improved} train a student to take long-stride shortcuts across trajectories. However, because these multi-step shortcuts lack direct ground-truth velocity from the teacher, traditional approaches rely on complex consistency~\citep{consistencymodels,Luo2023LatentCM,kim2024consistency}, distribution-matching~\citep{yin2024onestep,yin2024improved}, or adversarial~\citep{cheng2025twinflowrealizingonestepgeneration} objectives, which often suffer from gradient instability and mode collapse~\citep{piflow}. While recent policy-based distillation methods~\citep{piflow,yang2025arcflow} mitigate this by modeling dynamic policies over large time intervals, they typically enforce a monolithic spatial parameterization over the entire velocity field. Such shared parameterization hinders learning of the non-uniform dynamics across distinct denoising stages, leading to severe detail loss and fidelity degradation when compressed to extreme few-step (\textit{e.g.}, 1--4 step) regimes.


Feature caching, on the other hand, skips redundant computation by reusing or forecasting representations across adjacent steps~\citep{li2023FasterDiffusion,selvaraju2024fora,chen2024delta-dit}. While early works directly copy historical features~\citep{ma2024deepcache}, recent schemes turn to predicting features through linear extrapolation~\citep{liu2024timestep}, Taylor expansions~\citep{liu2025reusingforecastingacceleratingdiffusion}, or higher-order polynomial forecasting~\citep{zhengFoCa2025} to account for temporal drift. These methods fundamentally presuppose fine-grained temporal continuity across dense sampling trajectories. However, under aggressive caching ratios or large temporal intervals, fixed heuristic extrapolation rules break down against the complex, highly non-linear evolution of high-dimensional diffusion states~\citep{zou2026discaacceleratingvideodiffusion}. As a result, the accumulated caching errors eventually manifest as severe visual artifacts and semantic degradation.

An intuitive approach to breaching the speed ceiling is to synthesize step distillation with feature caching in a learnable manner. Yet, directly compounding them leads to catastrophic failure. As illustrated in Fig.~\ref{fig:intro}(a), dense trajectories preserve the temporal smoothness that validates feature extrapolation. In contrast, aggressive step distillation drastically sparsifies sampling time steps along the trajectory (Fig.~\ref{fig:intro}(b)), which could cause sharp cross-step feature differences to surge exponentially. Under such severe inter-step disparity, heuristic extrapolation completely collapses. Although some post-hoc methods append learnable cache predictors to pre-distilled models~\citep{zou2026discaacceleratingvideodiffusion,li2026onepointxdistill}, their decoupled training cannot be easily adapted to the student's intrinsic trajectory shifts, necessitating intricate adversarial losses and still yielding marginal generation quality.

To resolve these issues, we propose \textbf{CacheFlow}, a unified joint training framework that harmonizes step distillation and feature caching through a frequency-aware perspective (Fig.~\ref{fig:intro}(c)). We fundamentally re-examine trajectory dynamics in the spectral domain and uncover a critical insight: \textbf{quality collapse under aggressive acceleration stems from asynchronous frequency evolution.} Specifically, \textit{low-frequency global structures stabilize rapidly in early steps, presenting immense temporal redundancy; conversely, high-frequency textures and details exhibit dramatic, non-linear cross-step fluctuations that monolithic policies and heuristic extrapolation fail to capture.} 
Following this insight, CacheFlow addresses both distillation and caching through three coordinated designs: 
\begin{itemize}[leftmargin=*]
\item \textbf{Frequency-Aware Policy Distillation:} By decoupling frequency bands in the spatial parameterization, the student predicts a multi-band generative policy at each step. Modeling each band's temporal evolution independently explicitly preserves high-frequency details while stabilizing low-frequency semantics, providing high-fidelity teacher-trajectory imitation even under sparse sampling.
\item \textbf{Learnable Cross-Step Cache Predictor:} To replace rigid handcrafted extrapolation rules, we use a lightweight, data-driven MLP predictor. Operating directly within the distilled state space, it accurately captures the non-linear cross-step feature dynamics of skipped transformer blocks.
\item \textbf{End-to-End Joint Optimization:} Crucially, we train the frequency-aware student policy and the cache predictor jointly under unified teacher-trajectory supervision. This collaborative optimization allows the student to actively adapt to cached feature approximations, reducing error accumulation associated with conventional two-stage or training-free pipelines.
\end{itemize}
\begin{figure*}[!t]
    \centering
    \includegraphics[width=\linewidth]{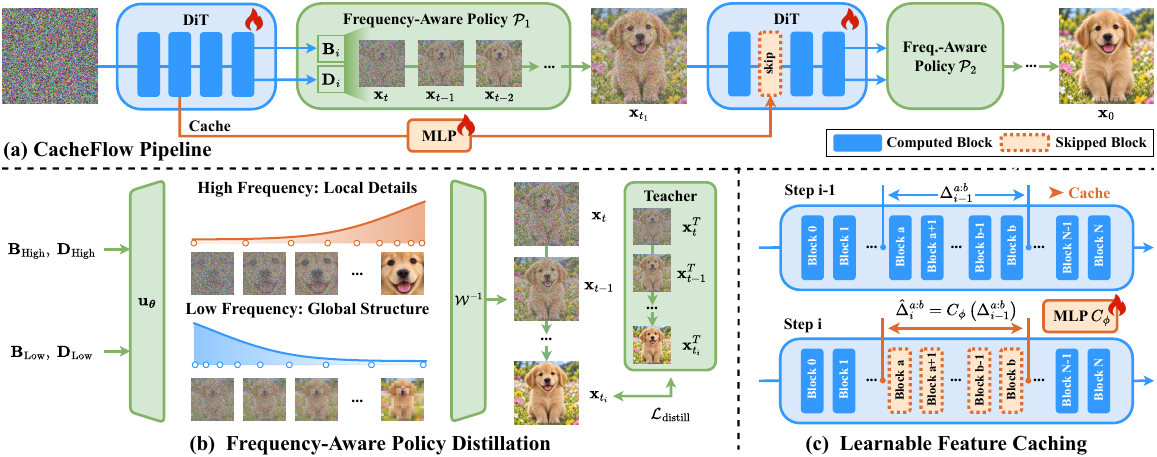}
    \vspace{-15pt}
    \caption{\textbf{Overview of CacheFlow.} \textbf{(a) CacheFlow Pipeline:} The DiT backbone predicts a frequency-aware policy to advance each denoising interval, while cached features allow selected blocks to be skipped. \textbf{(b) Frequency-Aware Policy Distillation:} Frequency bands are modeled independently to capture their temporal dynamics and accurately match the teacher's trajectory. \textbf{(c) Learnable Feature Caching:} A lightweight MLP predicts current-step feature changes from the preceding-step cache and is jointly optimized.}
    \label{fig:method_overview}
    \vspace{-15pt}

\end{figure*}

We conduct comprehensive evaluations across text-to-image and image editing benchmarks, including FLUX.1-dev, Qwen-Image, Qwen-Image-Edit, and Qwen-Image-2.1. CacheFlow achieves measured inference speedups of 29.20$\!\times\!$, 55.31$\!\times\!$, 21.67$\!\times\!$, and 18.54$\!\times\!$ on these four models, while preserving visual fidelity comparable to the original multi-step teacher models and establishing a superior quality--efficiency Pareto frontier over existing methods.



In summary, our key contributions are as follows:
\begin{itemize}[leftmargin=*]
\item \textbf{A Unified Framework for Distillation and Caching.} We propose the first end-to-end framework that jointly optimizes policy-based step distillation and feature caching along the same trajectory, reducing both the number of sampling steps and the per-step computation.
\item \textbf{Frequency-Aware Policy Distillation.} We identify the asynchronous evolution across frequency bands under extreme step compression and propose a multi-band policy distillation strategy to imitate teacher trajectories and alleviate high-frequency collapse.
\item \textbf{Learnable Feature Caching with Error Co-adaptation.} We replace heuristic extrapolation with a lightweight learnable cache predictor and jointly train it with the student, allowing the model to dynamically compensate for cache errors without relying on auxiliary adversarial objectives.
\item \textbf{Advanced Acceleration Performance.} Across generation and editing tasks on multiple large-scale DiTs, CacheFlow achieves 1.20--1.27$\!\times\!$ faster inference than state-of-the-art ArcFlow while maintaining visual quality comparable to the original multi-step teacher models.
\end{itemize}

\section{Related Works}

\noindent\textbf{Sampling timestep reduction} reduces the number of sampling steps while preserving generation quality~\citep{dong2025glance,dong2026glanceforcing,wang2026ibflow,zhang2026codmd,wang2026liveedit,ma2026livelight,zhou2026osor}. \citet{salimans2022progressive} and \citet{meng2022on} progressively compress teacher trajectories, while Consistency Models~\citep{consistencymodels}, LCM~\citep{Luo2023LatentCM}, and CTM~\citep{kim2024consistency} learn consistent mappings between trajectory states. Recently, DMD~\citep{yin2024onestep}, SenseFlow~\citep{ge2025senseflowscalingdistributionmatching}, and TwinFlow~\citep{cheng2025twinflowrealizingonestepgeneration} further employ distribution-matching or adversarial objectives for training. In contrast, $\pi$-Flow~\citep{piflow} predicts a generative policy at each step to imitate the teacher velocity, while ArcFlow~\citep{yang2025arcflow} adds a momentum term to improve prediction. 
Despite stable trajectory supervision, their shared spatial parameterization hinders learning of non-uniform dynamics across denoising stages.



\noindent\textbf{Model compression} reduces computation through knowledge distillation~\citep{li2024snapfusion,lin2026visd,zhu2026comet,liu2026visualadvantage}, structured pruning~\citep{structural_pruning_diffusion,zhu2024dipgo}, quantization~\citep{shang2023post,kim2025ditto,hu2026tempokv}, and token reduction~\citep{bolya2023tomesd,kim2024tofu,zhang2024tokenpruningcachingbetter,zheng2025compute,cai2026focused,qin2026avits,yan2026specedit,zhou2026rematch,wu2026visionmeetslanguage}. However, these methods require additional training and can degrade severely under overly aggressive compression.

\noindent\textbf{Feature caching} exploits temporal redundancy between adjacent denoising steps to reuse intermediate features~\citep{liu2025surveycache,shen2026beyond,shen2026gaussianprocessfeaturecache,cheng2026zcache,yan2025eedit,ma2025followyouremojifaster,ma2025magcache,liu2026linca}. FasterDiffusion~\citep{li2023FasterDiffusion} and DeepCache~\citep{ma2024deepcache} apply caching to U-Nets; FORA~\citep{selvaraju2024fora} and $\Delta$-DiT~\citep{chen2024delta-dit} extend it to DiTs. ToCa~\citep{zou2024accelerating}, DuCa~\citep{zou2024DuCa}, and TeaCache~\citep{liu2024timestep} further adopt adaptive strategies. To further improve accuracy, TaylorSeer~\citep{liu2025reusingforecastingacceleratingdiffusion} extrapolates features through Taylor expansion, while FoCa~\citep{zhengFoCa2025} models feature evolution as an ODE. Nevertheless, predefined rules and functions can accumulate errors as the caching interval increases. 




\begin{figure*}[!t]
    \centering

    \includegraphics[width=\textwidth]{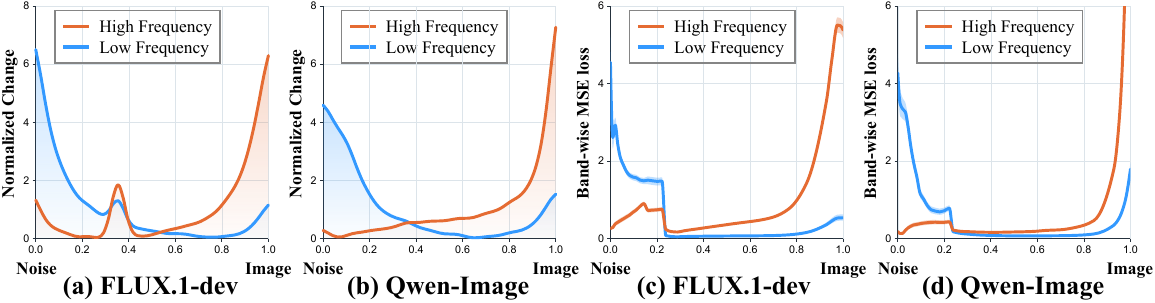}
    \vspace{-15pt}
    \caption{\textbf{(a)-(b) Frequency dynamics of denoising trajectories. (c)-(d) MSE loss of frequency bands during stable training.}}
    \label{fig:frequency_dynamics}
    \vspace{-15pt}

\end{figure*}
\section{CacheFlow}

\subsection{Preliminaries}

\noindent\textbf{Flow Matching.} Given a data sample $\mathbf x_0\sim p_{\mathrm{data}}$ and Gaussian noise $\boldsymbol\epsilon\sim\mathcal N(0,I)$, Flow Matching~\citep{lipman2023flowmatchinggenerativemodeling} constructs a continuous transformation from the data distribution to the noise distribution through the probability path $\mathbf x_t=(1-t)\mathbf x_0+t\boldsymbol\epsilon$ and learns a conditional velocity field satisfying $\frac{\mathrm d\mathbf x_t}{\mathrm dt}=\mathbf v_{\boldsymbol\theta}(\mathbf x_t,t)$ by minimizing $\mathcal L_{\mathrm{FM}}(\boldsymbol\theta)=\mathbb E_{\mathbf x_0,\boldsymbol\epsilon,t}\|\mathbf v_{\boldsymbol\theta}(\mathbf x_t,t)-(\boldsymbol\epsilon-\mathbf x_0)\|_2^2$. At inference time, $\mathbf x_0$ is obtained by solving the ODE backward from $t=1$ to $t=0$. However, high-accuracy ODE solving typically requires repeated evaluations of the velocity network at multiple timesteps, resulting in substantial inference overhead.

\noindent\textbf{Step Distillation.} Given timesteps $1=t_0>t_1>\cdots>t_J=0$, at the $j$-th step, the student learns to directly approximate the teacher transition $\mathbf x_{t_{j+1}}=\mathbf x_{t_j}+\int_{t_j}^{t_{j+1}}\mathbf v_T(\mathbf x_t,t)\,\mathrm dt$ from $\mathbf x_{t_j}$. In policy-based distillation~\citep{piflow}, the student $G_{\boldsymbol\theta}$ performs one forward pass at the beginning of each step and produces a policy $\mathcal P_j$. The velocity function defined by this policy advances the trajectory through multiple low-cost substeps and directly imitates the teacher velocity, simplifying the complex optimization objectives required by distribution-matching, consistency, or adversarial distillation and improving training stability. However, existing policies typically model the interval-wise velocity as a whole in the original latent space, making it difficult to precisely characterize the temporal variations of different components along the teacher trajectory.

\noindent\textbf{Feature Caching.}
Let a DiT consist of $L$ consecutive Transformer blocks $\{g_l\}_{l=1}^{L}$, and let $\mathbf h_i^l$ denote the input feature to the $l$-th block at the $i$-th step. Naive caching~\citep{ma2024deepcache,chen2024delta-dit} directly reuses a feature computed at a previous step, i.e., $\widehat{\mathbf h}_i^{l+1}=\mathbf h_{i-1}^{l+1}=g_l(\mathbf h_{i-1}^l)$, thereby bypassing the evaluation of $g_l$. Prediction-based caching~\citep{liu2024timestep,liu2025reusingforecastingacceleratingdiffusion,zhengFoCa2025} instead estimates $g_l(\mathbf h_i^l)$ from historical features using prediction functions such as linear extrapolation, Taylor expansion, or higher-order polynomials. These methods exploit feature continuity between adjacent denoising steps to reduce the cost of each network evaluation, but their performance depends heavily on handcrafted prediction functions. At high acceleration ratios, errors accumulate rapidly and substantially degrade generation quality.


\subsection{Frequency-Aware Policy Distillation}

In diffusion distillation, temporal dynamics are highly non-uniform across different noise levels. We therefore apply Haar DWT~\citep{pavasovic2026wait} to the denoising trajectories of Flow Matching models and measure each frequency band's variation using $\mathrm{Normalized\ Change}_{q,i}=\allowbreak\|\mathbf f_{q,i+1}-\mathbf f_{q,i}\|_2/\allowbreak\max_j\|\mathbf f_{q,j}\|_2$, where $\mathbf f_{q,i}$ denotes the velocity of band $q$ at denoising step $i$. As shown in Fig.~\ref{fig:frequency_dynamics}(a)--(b), low-frequency components change rapidly during the early denoising stage to establish global structure, whereas high-frequency components change more rapidly during the later stage to refine textures and details. This requires policy learning to accommodate temporal dynamics across different scales, whereas monolithic spatial parameterization mixes frequency bands within the same output channels, making it prone to spectral bias and capacity competition. Without carefully designed timestep weighting of the loss, the model struggles to accommodate the evolving dynamics across different stages.

Building on this observation, we propose a frequency-aware velocity policy that acts as an implicit, scale-aware temporal reweighting mechanism through bandwise parameterization. For an arbitrary denoising step from $t_s$ to $t_e$, the student performs a single network evaluation at the starting state $\mathbf x_{t_s}$ and produces a frequency policy $\mathcal P=G_{\boldsymbol\theta}(\mathbf x_{t_s},t_s)$. The policy uses $\mathbf u_{\boldsymbol\theta,q}(t)$ to denote the $q$-th frequency-band component of the predicted velocity, and reconstructs the complete velocity through the inverse transform $\mathcal W^{-1}$:
\begin{equation}
\mathbf v_{\boldsymbol\theta}\left(t\mid\mathbf x_{t_s},t_s\right)
=
\mathcal W^{-1}
\left\{\mathbf u_{\boldsymbol\theta,q}(t)\right\}_{q=1}^{Q}.
\label{eq:frequency_policy}
\end{equation}
We implement $\mathcal W$ using Haar DWT, which decomposes the velocity into four frequency-band components $\mathcal Q=\{LL,LH,HL,HH\}$. Its orthogonality and invertibility preserve all information in the spatial velocity and allow it to be reconstructed losslessly. For each band, we model its temporal variation as $\mathbf u_{\boldsymbol\theta,q}(t)=\mathbf B_q+(t-t_s)\mathbf D_q$, where $\mathbf B_q$ and $\mathbf D_q$ denote the baseline spectral response and evolution direction of the corresponding frequency-band component. This parameterization decouples gradient paths across frequency bands in the network output head.

The frequency-aware policy rolls out the complete trajectory over the corresponding interval through low-cost ODE integration substeps, and we simply match the student-predicted velocity to the frozen teacher velocity. Specifically, let $t_s=t_0>\cdots>t_{M+1}=t_e$. For each subinterval $[t_{i+1},t_i]$, we define $t_{\mathrm m}=\lambda t_i+(1-\lambda)t_{i+1}$ and obtain the corresponding state by sequentially integrating the teacher and student velocities:
\begin{equation}
\mathbf x_{t_{i+1}}
=
\mathbf x_{t_i}
+
\int_{t_i}^{t_{\mathrm m}}
\mathbf v_T(\mathbf x_t,t)\,\mathrm dt
+
\int_{t_{\mathrm m}}^{t_{i+1}}
\mathbf v_{\boldsymbol\theta}
\left(t\mid\mathbf x_{t_s},t_s\right)\,\mathrm dt .
\label{eq:mixed_trajectory}
\end{equation}
Here, $\lambda$ gradually increases from $0$ to $1$ during training. Accordingly, intermediate states are constructed primarily along the teacher trajectory at the beginning of training and progressively transition to the student's own trajectory, allowing the student to correct state deviations encountered during inference. Given an intermediate state $\mathbf x_t$, we directly minimize the discrepancy between the predicted velocity and the teacher velocity through MSE loss:
\begin{equation}
\mathcal L_{\mathrm{distill}}
=
\mathbb E_{t,\mathbf x_t}
\left[
\left\|
\mathbf v_{\boldsymbol\theta}
\left(t\mid\mathbf x_{t_s},t_s\right)
-
\mathbf v_T(\mathbf x_t,t)
\right\|_2^2
\right].
\label{eq:distillation_objective}
\end{equation}
Let $\mathbf e(t,\mathbf x_t)=\allowbreak\mathbf v_{\boldsymbol\theta}(t\mid\mathbf x_{t_s},t_s)-\allowbreak\mathbf v_T(\mathbf x_t,t)$, with low- and high-frequency loss $L(t,\mathbf x_t)=\|\mathcal W_{LL}\mathbf e(t,\mathbf x_t)\|_2^2$, $H(t,\mathbf x_t)=\sum_{q\in\{LH,HL,HH\}}\|\mathcal W_q\mathbf e(t,\mathbf x_t)\|_2^2$. By Parseval's identity, the spatial velocity loss equals the sum of the bandwise losses, i.e., $\mathcal L_{\mathrm{distill}}=\mathbb E_{t,\mathbf x_t}[L(t,\mathbf x_t)+H(t,\mathbf x_t)]$. We further average and normalize  $L(t,\mathbf x_t)$ and $H(t,\mathbf x_t)$ over the final 1,000 steps of stable training. As shown in Fig.~\ref{fig:frequency_dynamics}(c)--(d), our frequency policy supervises the establishment of global structure with higher low-frequency loss weights during early denoising, and the refinement of local details with higher high-frequency loss weights during late denoising, consistent with our observations in Fig.~\ref{fig:frequency_dynamics}(a)--(b). Without relying on heuristic temporal loss weighting, CacheFlow adaptively learns the evolution rates at different scales and provides implicit dynamic reweighting during optimization, better accommodating the evolving dynamics across different denoising stages.

\subsection{Learnable Feature Caching}

Existing distillation methods typically have a finite compression limit, and further reducing the number of sampling steps often leads to severe quality degradation. An intuitive idea is to further reduce the per-step computation through feature caching. However, step distillation substantially enlarges the sampling interval, causing the handcrafted prediction functions used by existing caching methods to produce huge cross-step errors. To address it, we introduce a lightweight, learnable cache predictor that learns the cross-step feature changes in a data-driven manner.

Specifically, let $g_{a:b}=g_b\circ\cdots\circ g_a$ denote a selected segment of consecutive Transformer blocks, which maps the input feature $\mathbf h_i^a$ at the $i$-th step to the output feature $\mathbf h_i^{b+1}=g_{a:b}(\mathbf h_i^a)$. We partition the sampling steps into non-overlapping adjacent pairs. For any pair $(i-1,i)$, the segment is fully evaluated at the preceding step and its feature change $\Delta_{i-1}^{a:b}$ is cached. At the subsequent step, a lightweight predictor $C_{\boldsymbol\phi}$ estimates the current incremental change $\widehat{\Delta}_i^{a:b}$, allowing the segment output to be recovered while bypassing the corresponding blocks:
\begin{equation}
\begin{aligned}
\Delta_{i-1}^{a:b}
=
\mathbf h_{i-1}^{b+1}-\mathbf h_{i-1}^a,
\quad
\widehat{\mathbf h}_i^{b+1}
=
\mathbf h_i^a+C_{\boldsymbol\phi}\!\left(\Delta_{i-1}^{a:b}\right).
\label{eq:feature_prediction}
\end{aligned}
\end{equation}
Compared with directly reusing historical features or employing handcrafted prediction functions, the data-driven cache predictor better captures cross-step feature changes and recovers the current-step output accurately. We implement $C_{\boldsymbol\phi}$ as a lightweight residual MLP. Empirically, the cache predictor introduces less than $0.4\%$ of the parameters of the original diffusion model and less than $0.1\%$ additional inference latency, while effectively recovering the features of the skipped blocks.

\subsection{Joint Training of Distillation and Caching}

Within each adjacent pair, the preceding step fully evaluates the network and caches its features, while the subsequent step uses the cache predictor to bypass the selected blocks. Each denoising step uses the frequency policy predicted at its starting point to extrapolate the complete velocity over the interval, while the velocity-matching objective jointly optimizes the student model and cache predictor. Because the predicted cached features directly contribute to the student velocity, teacher supervision continuously corrects caching errors. Meanwhile, the student model progressively learns intermediate representations that are more amenable to cross-step prediction and reuse. This co-adaptation continually reduces trajectory-matching deviations and caching errors without introducing additional complex reconstruction or adversarial objectives, delivering stable speedups while preserving generation quality.

\newcommand{\mainviswidth}{1.0\linewidth}
\newcommand{\editviswidth}{1.0\linewidth}

\begin{table*}[!t]
\centering
    \centering
    \caption{\textbf{Quantitative comparisons on FLUX.1-dev}. \textit{Latency(s)} and \textit{Speed} are measured on the DiT path.}
    \vspace{-5pt}
    \label{tab:main_results_flux}
    \resizebox{\textwidth}{!}{%
        \setlength{\tabcolsep}{3pt}
        \begin{tabular}{lccccccccccc}
        \toprule
        \multirow{2}{*}{\textbf{Model}} &
        \multirow{2}{*}{\textbf{Type}} &
        \multicolumn{3}{c}{\textbf{Acceleration}} &
        \multirow{2}{*}{\textbf{GenEval\textuparrow}} &
        \multirow{2}{*}{\textbf{DPG-Bench\textuparrow}} &
        \multicolumn{5}{c}{\textbf{OneIG-Bench}} \\
        \cmidrule(lr){3-5}
        \cmidrule(lr){8-12}
        & &
        \textbf{NFE\textdownarrow} &
        \textbf{Latency(s)\textdownarrow} &
        \textbf{Speed\textuparrow} & & &
        \textbf{Alignment\textuparrow} &
        \textbf{Text\textuparrow} &
        \textbf{Diversity\textuparrow} &
        \textbf{Style\textuparrow} &
        \textbf{Reasoning\textuparrow} \\
        \midrule
        FLUX.1-dev~\citep{flux2024} &  & 50 & 9.815 & 1.00$\!\times\!$ & 0.66 & 84.16 & 0.790 & 0.556 & 0.238 & 0.307 & 0.257 \\
        \midrule
        FORA~\citep{selvaraju2024fora}       & \multirow{4}{*}{\verticaltype{Feature}{Caching}} & 6 & 1.930 & 5.09$\!\times\!$ & 0.56 & 77.97 & 0.727 & 0.112 & 0.147 & 0.249 & 0.188 \\
        TeaCache~\citep{liu2024timestep}   & & 6 & 1.310 & 7.49$\!\times\!$ & 0.58 & 78.58 & 0.724 & 0.158 & 0.143 & 0.222 & 0.219 \\
        TaylorSeer~\citep{liu2025reusingforecastingacceleratingdiffusion} & & 6 & 2.252 & 4.36$\!\times\!$ & 0.42 & 78.73 & 0.675 & 0.188 & 0.208 & 0.194 & 0.205 \\
        FoCa~\citep{zhengFoCa2025}       & & 6 & 1.931 & 5.08$\!\times\!$ & 0.60 & 81.56 & 0.752 & 0.175 & 0.141 & 0.250 & 0.215 \\
        \midrule
        SenseFlow~\citep{ge2025senseflowscalingdistributionmatching}  & \multirow{3}{*}{\verticaltype{Step}{Distillation}} & 2 & 0.435 & 22.56$\!\times\!$ & 0.60 & 79.86 & 0.743 & 0.230 & 0.139 & 0.341 & 0.212 \\
        $\pi$-Flow~\citep{piflow} & & 2 & 0.424 & 23.15$\!\times\!$ & 0.58 & 82.36 & 0.764 & 0.141 & 0.216 & 0.332 & 0.212 \\
        ArcFlow~\citep{yang2025arcflow}    & & 2 & 0.427 & 22.99$\!\times\!$ & \underline{0.65} & 84.29 & 0.798 & \underline{0.368} & 0.210 & 0.350 & 0.224 \\
        \midrule
        \rowcolor{gray!15}
        \textbf{CacheFlow (w/o Cache)} & & 2 & 0.429 & 22.89$\!\times\!$ & \textbf{0.66} & \textbf{84.72} & \textbf{0.816} & \textbf{0.395} & \textbf{0.241} & \textbf{0.372} & \textbf{0.241} \\
        \rowcolor{gray!15}
        \textbf{CacheFlow-Medium}      & & 1.75 & \underline{0.373} & \underline{26.34}$\!\times\!$ & \textbf{0.66} & \underline{84.36} & \underline{0.803} & 0.357 & \underline{0.238} & \underline{0.362} & \underline{0.230} \\
        \rowcolor{gray!15}
        \textbf{CacheFlow-Fast}        & & 1.58 & \textbf{0.336} & \textbf{29.20}$\!\times\!$ & \underline{0.65} & 84.08 & 0.792 & 0.344 & 0.229 & 0.356 & 0.217 \\
        \bottomrule
        \end{tabular}%
    }

\par\vspace{0pt}
    \centering
    \caption{\textbf{Quantitative comparisons on Qwen-Image and Qwen-Image-2.1}. \textit{Latency(s)} and \textit{Speed} are measured on the DiT path.}
    \vspace{-5pt}
    \label{tab:main_results_qwen}
    \resizebox{\textwidth}{!}{%
        \setlength{\tabcolsep}{3pt}
        \begin{tabular}{lccccccccccc}
        \toprule
        \multirow{2}{*}{\textbf{Model}} &
        \multirow{2}{*}{\textbf{Type}} &
        \multicolumn{3}{c}{\textbf{Acceleration}} &
        \multirow{2}{*}{\textbf{GenEval\textuparrow}} &
        \multirow{2}{*}{\textbf{DPG-Bench\textuparrow}} &
        \multicolumn{5}{c}{\textbf{OneIG-Bench}} \\
        \cmidrule(lr){3-5}
        \cmidrule(lr){8-12}
        & &
        \textbf{NFE\textdownarrow} &
        \textbf{Latency(s)\textdownarrow} &
        \textbf{Speed\textuparrow} & & &
        \textbf{Alignment\textuparrow} &
        \textbf{Text\textuparrow} &
        \textbf{Diversity\textuparrow} &
        \textbf{Style\textuparrow} &
        \textbf{Reasoning\textuparrow} \\
        \midrule
        Qwen-Image~\citep{wu2025qwenimagetechnicalreport} &  & 50$\!\times\!$2 & 18.437 & 1.00$\!\times\!$ & 0.87 & 88.32 & 0.880 & 0.888 & 0.194 & 0.427 & 0.306 \\
        \midrule
        FORA~\citep{selvaraju2024fora}       & \multirow{4}{*}{\verticaltype{Feature}{Caching}} & 6$\!\times\!$2 & 4.141 & 4.45$\!\times\!$ & 0.45 & 50.96 & 0.478 & 0.427 & 0.165 & 0.326 & 0.198 \\
        TeaCache~\citep{liu2024timestep}   & & 6$\!\times\!$2 & 2.328 & 7.92$\!\times\!$ & 0.80 & 79.01 & 0.738 & 0.548 & 0.178 & 0.343 & 0.251 \\
        TaylorSeer~\citep{liu2025reusingforecastingacceleratingdiffusion} & & 6$\!\times\!$2 & 4.750 & 3.88$\!\times\!$ & 0.63 & 77.38 & 0.700 & 0.382 & 0.182 & 0.301 & 0.204 \\
        FoCa~\citep{zhengFoCa2025}       & & 6$\!\times\!$2 & 4.208 & 4.38$\!\times\!$ & 0.69 & 79.17 & 0.726 & 0.520 & 0.177 & 0.331 & 0.231 \\
        \midrule
        Lightning~\citep{qwen_image_lightning} & \multirow{4}{*}{\verticaltype{Step}{Distillation}} & 2 & 0.453 & 40.70$\!\times\!$ & \underline{0.85} & 88.42 & 0.875 & \underline{0.879} & 0.098 & 0.415 & \underline{0.292} \\
        $\pi$-Flow~\citep{piflow}           & & 2 & 0.397 & 46.44$\!\times\!$ & 0.83 & 86.45 & 0.837 & 0.634 & 0.176 & 0.382 & 0.259 \\
        TwinFlow~\citep{cheng2025twinflowrealizingonestepgeneration}             & & 2 & 0.482 & 38.25$\!\times\!$ & 0.82 & 87.01 & 0.862 & 0.825 & 0.130 & 0.364 & 0.267 \\
        ArcFlow~\citep{yang2025arcflow}              & & 2 & 0.401 & 45.98$\!\times\!$ & \underline{0.85} & 88.46 & \underline{0.877} & 0.853 & 0.182 & 0.421 & 0.289 \\
        \midrule
        \rowcolor{gray!15}
        \textbf{CacheFlow (w/o Cache)} & & 2 & 0.407 & 45.35$\!\times\!$ & \textbf{0.86} & \textbf{88.58} & \textbf{0.879} & \textbf{0.881} & \textbf{0.189} & \textbf{0.426} & \textbf{0.293} \\
        \rowcolor{gray!15}
        \textbf{CacheFlow-Medium}      & & 1.75 & \underline{0.357} & \underline{51.61}$\!\times\!$ & \textbf{0.86} & \underline{88.47} & \underline{0.877} & 0.870 & \underline{0.183} & \underline{0.425} & 0.289 \\
        \rowcolor{gray!15}
        \textbf{CacheFlow-Fast}        & & 1.63 & \textbf{0.333} & \textbf{55.31}$\!\times\!$ & \underline{0.85} & 88.40 & 0.867 & 0.862 & 0.177 & 0.423 & 0.278 \\
        \midrule
        Qwen-Image-2.1~\citep{qwen_image_21} & & 40 & 6.069 & 1.00$\!\times\!$ & 0.51 & 84.20 & 0.840 & 0.963 & 0.250 & 0.372 & 0.247 \\
        \midrule
        \rowcolor{gray!15}
        \textbf{CacheFlow (w/o Cache)} & & 2 & 0.419 & 14.47$\!\times\!$ & 0.51 & 83.76 & 0.825 & 0.912 & 0.298 & 0.347 & 0.234 \\
        \rowcolor{gray!15}
        \textbf{CacheFlow-Fast}        & & 1.69 & 0.327 & 18.54$\!\times\!$ & 0.50 & 83.61 & 0.802 & 0.884 & 0.291 & 0.332 & 0.219 \\
        \bottomrule
        \end{tabular}%
    }

\vspace{-15pt}
\end{table*}

\begin{table*}[!t]
\centering
\begin{minipage}{\textwidth}
\centering
    \includegraphics[width=\mainviswidth]{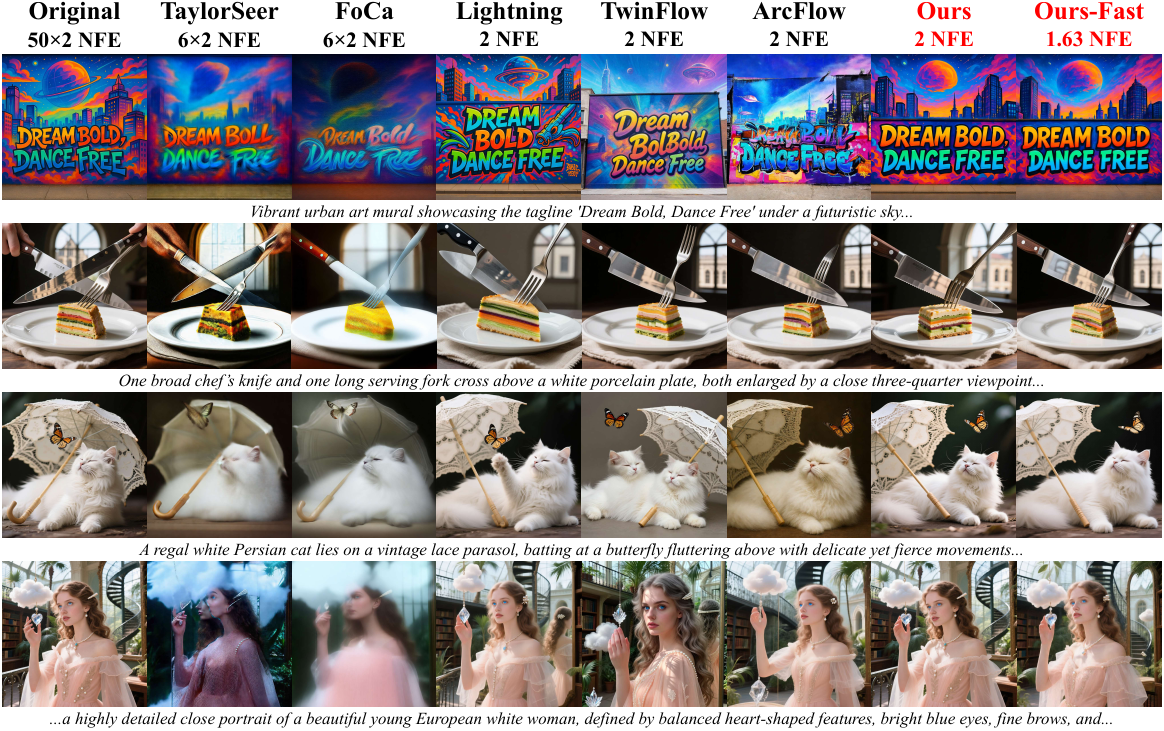}
    \vspace{-15pt}
    \captionof{figure}{\textbf{Visualization of acceleration methods on Qwen-Image.} CacheFlow better preserves visual quality and prompt fidelity.}
    \label{fig:qualitative_comparison}
\end{minipage}
\par\vspace{2pt}
    \centering
    \caption{\textbf{Quantitative comparisons on Qwen-Image-Edit and Qwen-Image-2.1}. \textit{Latency(s)} and \textit{Speed} are measured on the DiT path.}
    \vspace{-5pt}
    \label{tab:main_results_edit}
    \resizebox{\textwidth}{!}{%
        \setlength{\tabcolsep}{7pt}
        \begin{tabular}{lccccccccccc}
        \toprule
        \multirow{2}{*}{\textbf{Model}} &
        \multirow{2}{*}{\textbf{Type}} &
        \multicolumn{3}{c}{\textbf{Acceleration}} &
        \multicolumn{3}{c}{\textbf{GEdit-CN (Full)}} &
        \multicolumn{3}{c}{\textbf{GEdit-EN (Full)}} &
        \multirow{2}{*}{\textbf{ImgEdit\textuparrow}} \\
        \cmidrule(lr){3-5}
        \cmidrule(lr){6-8}
        \cmidrule(lr){9-11}
        & &
        \textbf{NFE\textdownarrow} &
        \textbf{Latency(s)\textdownarrow} &
        \textbf{Speed\textuparrow} &
        \textbf{G\_SC\textuparrow} &
        \textbf{G\_PQ\textuparrow} &
        \textbf{G\_O\textuparrow} &
        \textbf{G\_SC\textuparrow} &
        \textbf{G\_PQ\textuparrow} &
        \textbf{G\_O\textuparrow} & \\
        \midrule
        Qwen-Image-Edit~\citep{qwen_image_edit} & & 40$\!\times\!$2 & 34.859 & 1.00$\!\times\!$ & 7.44 & 7.03 & 6.87 & 7.39 & 6.86 & 6.71 & 4.22 \\
        \midrule
        FORA~\citep{selvaraju2024fora}       & \multirow{3}{*}{\verticaltype{Feature}{Caching}} & 8$\!\times\!$2 & 10.332 & 3.37$\!\times\!$ & 2.34 & 4.85 & 2.38 & 2.28 & 4.91 & 2.35 & 2.41 \\
        TaylorSeer~\citep{liu2025reusingforecastingacceleratingdiffusion} & & 8$\!\times\!$2 & 11.407 & 3.06$\!\times\!$ & 1.72 & 4.67 & 1.85 & 1.90 & 4.34 & 1.90 & 1.98 \\
        FoCa~\citep{zhengFoCa2025}       & & 8$\!\times\!$2 & 10.416 & 3.35$\!\times\!$ & 2.16 & 5.33 & 2.29 & 2.45 & 5.06 & 2.45 & 2.86 \\
        \midrule
        Lightning~\citep{qwen_image_lightning} & \multirow{2}{*}{\verticaltype{Step}{Distill.}} & 4 & \underline{1.899} & \underline{18.36}$\!\times\!$ & 7.35 & \underline{6.74} & 6.69 & 7.37 & 6.72 & 6.77 & 4.17 \\
        TwinFlow~\citep{cheng2025twinflowrealizingonestepgeneration}  & & 4 & 2.014 & 17.31$\!\times\!$ & 6.37 & 6.72 & 6.51 & 6.33 & \underline{6.73} & 6.51 & 4.06 \\
        \midrule
        \rowcolor{gray!15}
        \textbf{CacheFlow (w/o Cache)} & & 4 & 1.971 & 17.69$\!\times\!$ & \textbf{7.43} & \textbf{6.75} & \textbf{6.73} & \textbf{7.41} & \textbf{6.75} & \textbf{6.81} & \textbf{4.20} \\
        \rowcolor{gray!15}
        \textbf{CacheFlow-Fast}        & & 3.27 & \textbf{1.609} & \textbf{21.67}$\!\times\!$ & \underline{7.41} & 6.71 & \underline{6.72} & \underline{7.40} & 6.70 & \underline{6.79} & \underline{4.18} \\
        \midrule
        Qwen-Image-2.1~\citep{qwen_image_21} & & 40 & 7.258 & 1.00$\!\times\!$ & 7.97 & 7.85 & 7.31 & 8.80 & 8.16 & 8.21 & 4.18 \\
        \midrule
        \rowcolor{gray!15}
        \textbf{CacheFlow (w/o Cache)} & & 2 & 0.663 & 10.94$\!\times\!$ & 7.90 & 7.53 & 7.23 & 8.72 & 7.96 & 8.08 & 4.14 \\
        \rowcolor{gray!15}
        \textbf{CacheFlow-Fast}        & & 1.69 & 0.551 & 13.16$\!\times\!$ & 7.82 & 7.41 & 7.16 & 8.65 & 7.84 & 7.93 & 4.12 \\
        \bottomrule
        \end{tabular}%
    }

\vspace{-15pt}
\end{table*}

\begin{table*}[!t]
\centering
\begin{minipage}{\textwidth}
\centering
    \includegraphics[width=\editviswidth]{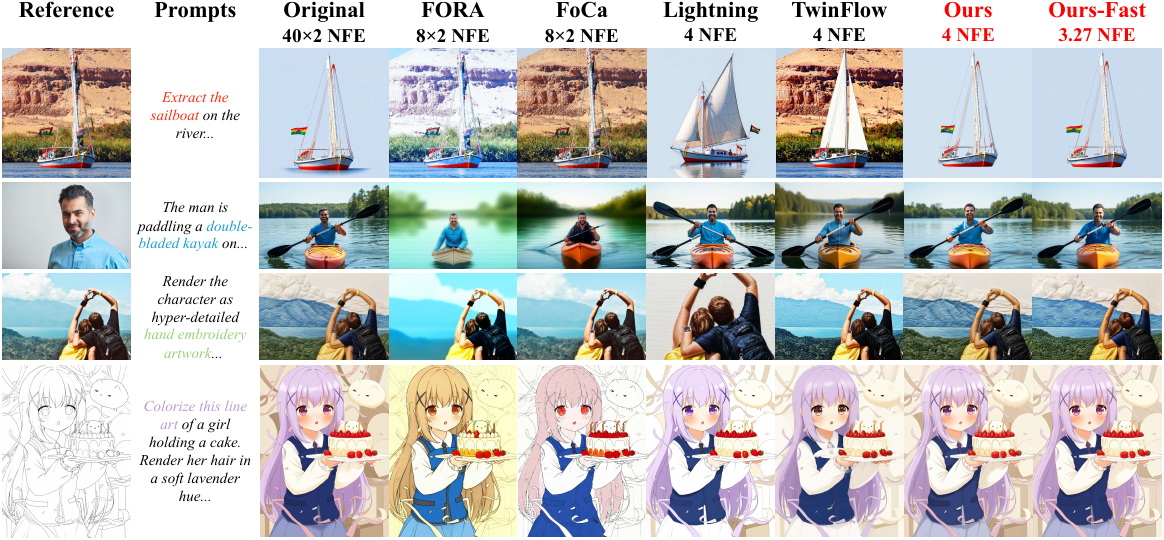}
    \vspace{-15pt}
    \captionof{figure}{\textbf{Visualization of acceleration methods on Qwen-Image-Edit.} CacheFlow better follows instructions and preserves details.}
    
    \label{fig:edit_qualitative_comparison}
\end{minipage}
\par\vspace{2pt}
\centering
\noindent\begin{minipage}[t]{0.5\textwidth}
    \vspace{0pt}
    \centering
    \caption{Component ablation of our joint training framework.}
    \label{tab:joint_ablation}
\end{minipage}\hfill
\begin{minipage}[t]{0.23\textwidth}
    \vspace{0pt}
    \centering
    \caption{Frequency transforms.}
    \label{tab:frequency_ablation}
\end{minipage}\hfill
\begin{minipage}[t]{0.23\textwidth}
    \vspace{0pt}
    \centering
    \caption{Predictor designs.}
    \label{tab:predictor_ablation}
\end{minipage}
\par
\vspace{-5pt}
\nointerlineskip
\noindent\begin{minipage}[t]{0.5\textwidth}
    \vspace{0pt}
    \centering
    \resizebox{\linewidth}{!}{%
        \setlength{\tabcolsep}{6pt}
        \renewcommand{\arraystretch}{1.021}
        \begin{tabular}{cccc|ccc}
            \toprule
            \multirow{2}{*}{\textbf{Var.}} &
            \textbf{Frequency} &
            \textbf{Learnable} &
            \textbf{Joint} &
            \multirow{2}{*}{\textbf{GenEval}$\uparrow$} &
            \multirow{2}{*}{\textbf{DPG}$\uparrow$} &
            \multirow{2}{*}{%
                \begin{tabular}{@{}c@{\,}c@{}}
                    \textbf{Cache} & \multirow{2}{*}{$\downarrow$} \\
                    \textbf{Error} &
                \end{tabular}%
            } \\
            & \textbf{Aware} &
            \textbf{Predictor} &
            \textbf{Training} & & & \\
            \midrule
            (1) & \xmark & \cmark & \cmark & 0.83 & 86.72 & 0.96 \\
            (2) & \cmark & \xmark & --     & 0.80 & 85.07 & 1.37 \\
            (3) & \cmark & \cmark & \xmark & 0.85 & 88.04 & 0.93 \\
            \rowcolor{gray!15}
            \textbf{Ours} & \cmark & \cmark & \cmark & \textbf{0.86} & \textbf{88.47} & \textbf{0.88} \\
            \bottomrule
        \end{tabular}%
    }
\end{minipage}\hfill
\begin{minipage}[t]{0.23\textwidth}
    \vspace{0pt}
    \centering
    \resizebox{\linewidth}{!}{%
        \setlength{\tabcolsep}{9.5pt}
        \renewcommand{\arraystretch}{1}
        \begin{tabular}{l|c}
    \toprule
    \multirow{2}{*}{\textbf{Transform} $(\mathcal W)$} &
    \multirow{2}{*}{\textbf{DPG}$\uparrow$} \\
    & \\
    \midrule
    DCT       & 88.43 \\
    FFT       & 87.96 \\
    Laplacian & 88.39 \\
    \rowcolor{gray!15}
    \textbf{Haar DWT (Ours)} & \textbf{88.47} \\
    \bottomrule
\end{tabular}\space\space
    }
\end{minipage}\hfill
\begin{minipage}[t]{0.23\textwidth}
    \vspace{0pt}
    \centering
    \resizebox{\linewidth}{!}{%
        \setlength{\tabcolsep}{10pt}
        \renewcommand{\arraystretch}{1.058}
        \begin{tabular}{l|c}
    \toprule
    \multirow{2}{*}{\textbf{Predictor} $(C_{\boldsymbol\phi})$} &
    \multirow{2}{*}{\textbf{DPG}$\uparrow$} \\
    & \\
    \midrule
    Blockwise MLP & 87.68 \\
    Deep ResMLP      & 88.21 \\
    DiT Block     & 88.45 \\
    \rowcolor{gray!15}
    \textbf{Simple MLP (Ours)} & \textbf{88.47} \\
    \bottomrule
\end{tabular}\space\space
    }
\end{minipage}

\par\vspace{5pt}
\begin{minipage}{\textwidth}
\vspace{0pt}
    \centering
    \begin{minipage}[t]{0.49\textwidth}
        \vspace{0pt}
\centering
    \includegraphics[width=\linewidth]{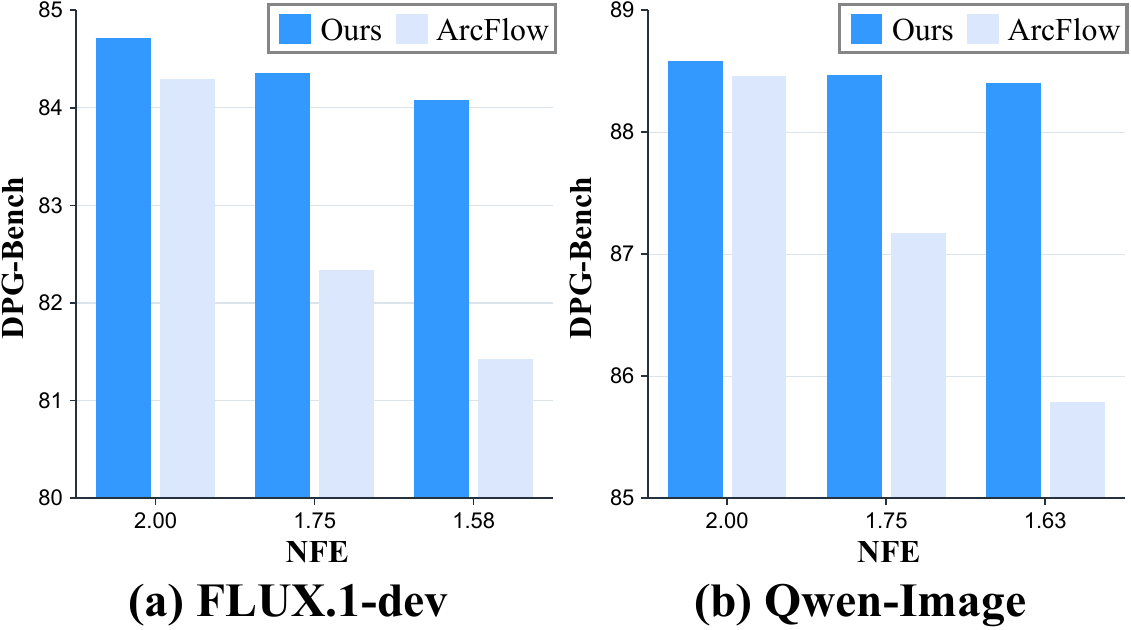}
    \vspace{-15pt}
    \captionof{figure}{\textbf{Comparison with ArcFlow at different NFEs.}}
    \label{fig:nfe_comparison}
    \end{minipage}\hfill
    \begin{minipage}[t]{0.49\textwidth}
        \vspace{0pt}
\centering
    \includegraphics[width=\linewidth]{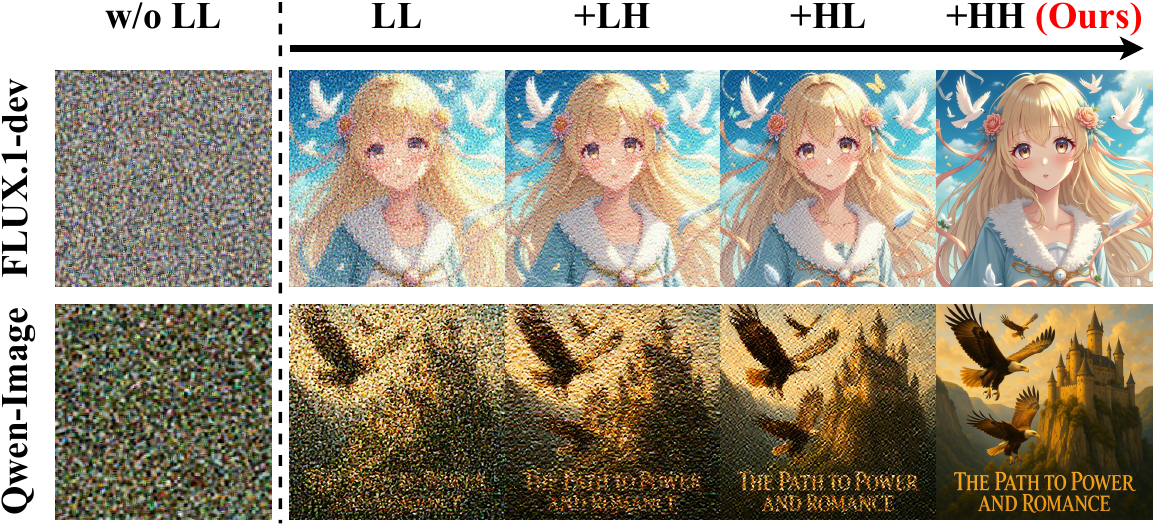}
    \vspace{-15pt}
    \captionof{figure}{\textbf{Frequency-band analysis.} \textit{Left}: high-frequency only. \textit{Right}: starting with low frequency band LL, different high frequency bands LH, HL and HH are progressively added.}
    \label{fig:frequency_band_accumulation}
    \end{minipage}
\end{minipage}
\vspace{-15pt}
\end{table*}

\section{Experiments}
\label{sec:experiments}


\subsection{Text-to-Image Generation}



\noindent\textbf{Setups.} We conduct experiments on FLUX.1-dev~\citep{flux2024}, Qwen-Image~\citep{wu2025qwenimagetechnicalreport}, and Qwen-Image-2.1~\citep{qwen_image_21}. To clearly compare performance, we define the effective NFE as the ratio of the number of Transformer blocks actually evaluated to the total number of blocks in the original model. For example, FLUX.1-dev contains 57 Transformer blocks, and skipping blocks 6--19 or 6--29 at the second step yields 1.75 or 1.58 NFE, respectively. We also report variants without caching for direct comparison with existing methods. Following prior work, we evaluate with GenEval~\citep{ghosh2023genevalobjectfocusedframeworkevaluating}, DPG-Bench~\citep{hu2024ella}, and OneIG-Bench~\citep{chang2025oneigbenchomnidimensionalnuancedevaluation}. See the appendix for more details.

\noindent\textbf{Quantitative results.} As shown in Tab.~\ref{tab:main_results_flux} and~\ref{tab:main_results_qwen}, CacheFlow outperforms existing acceleration methods across all backbones. At 2 NFE, it achieves \textbf{0.66/84.72}, \textbf{0.86/88.58}, and \textbf{0.51/83.76} on GenEval/DPG-Bench at \textbf{22.89$\!\times\!$}, \textbf{45.35$\!\times\!$}, and \textbf{14.47$\!\times\!$} speedups on FLUX.1-dev, Qwen-Image, and Qwen-Image-2.1, respectively. With learnable caching, it further boosts speedups up to \textbf{29.20$\!\times\!$}, \textbf{55.31$\!\times\!$}, and \textbf{18.54$\!\times\!$} while maintaining \textbf{0.65/84.08}, \textbf{0.85/88.40}, and \textbf{0.50/83.61}, demonstrating a strong quality--efficiency trade-off.

\noindent\textbf{Qualitative results.} As shown in Fig.~\ref{fig:qualitative_comparison}, feature-caching methods exhibit evident blurring and artifacts, while few-step distillation methods suffer from distorted text (1$^\text{st}$ row), errors in complex relationships (2$^\text{nd}$ row), malformed objects (3$^\text{rd}$ row), or style shifts (4$^\text{th}$ row). Notably, even the original multi-step model sometimes fails to accurately follow the prompt (the extra knife in row 2, column 1). In contrast, CacheFlow preserves clear structures and accurate interactions even at a higher acceleration ratio.

\subsection{Image Editing}

\noindent\textbf{Setups.} We conduct experiments on Qwen-Image-Edit~\citep{qwen_image_edit} and Qwen-Image-2.1~\citep{qwen_image_21}. Following prior work, we evaluate with GEdit~\citep{liu2025step1x} and ImgEdit-Bench~\citep{ye2025imgedit}. See the appendix for more details.

\noindent\textbf{Quantitative results.} As shown in Tab.~\ref{tab:main_results_edit}, CacheFlow also outperforms existing acceleration methods on image editing. On Qwen-Image-Edit, it achieves \textbf{6.73/6.81} on GEdit-CN/EN and \textbf{4.20} on ImgEdit at \textbf{17.69$\!\times\!$} speedup. With learnable caching, it further reaches \textbf{21.67$\!\times\!$} while preserving \textbf{6.72/6.79} and \textbf{4.18}. On Qwen-Image-2.1, it also delivers \textbf{10.94$\!\times\!$} and \textbf{13.16$\!\times\!$} speedups with \textbf{7.23/8.08/4.14} and \textbf{7.16/7.93/4.12}, showing strong cross-task generalization.

\noindent\textbf{Qualitative results.} Fig.~\ref{fig:edit_qualitative_comparison} shows that existing methods exhibit instruction-following failure (1$^\text{st}$ row), structural inconsistency (2$^\text{nd}$ row), unedited-region corruption (3$^\text{rd}$ row), and fine-detail degradation (4$^\text{th}$ row). In contrast, CacheFlow accurately performs the target edits while preserving unedited regions, subject structure and details.

\subsection{Ablation Studies}

\leavevmode\textbf{Framework components.}
Tab.~\ref{tab:joint_ablation} validates each core design of CacheFlow, with cache error measured by NMSE. (1) Replacing the frequency-aware policy with a spatial-domain linear policy introduces capacity competition across frequency bands, dropping GenEval and DPG by 3.5\% and 2.0\%. (2) Replacing the learnable predictor with direct cached-residual reuse, while continuing student training, spikes cache error by 55.7\% with noticeable visual degradation, proving that training-free caching cannot accommodate enlarged cross-step shifts. (3) Decoupling the pipeline into stagewise training hinders co-adaptation between distillation and caching, triggering a 5.7\% surge in cache error, 1.2\% and 0.5\% drop in GenEval and DPG. In contrast, our complete framework achieves the best generation fidelity and minimal cache error across all settings. 

\noindent\textbf{Frequency transforms.}
As Tab.~\ref{tab:frequency_ablation} shows, CacheFlow remains robust across diverse spectral decompositions. Haar DWT achieves the best performance owing to its orthogonality, invertibility, and compact spatial support, which guarantee lossless reconstruction while cleanly disentangling structural semantics from high-frequency textures.

\noindent\textbf{Predictor designs.}
As shown in Tab.~\ref{tab:predictor_ablation}, increasing network depth or adopting heavy DiT blocks yields diminishing returns. In contrast, a lightweight MLP achieves superior quality while introducing negligible overhead ($<$0.4\% base parameters and 0.1\% additional latency), striking an ideal balance between capacity and efficiency.

\subsection{Performance across NFE Budgets}

Fig.~\ref{fig:nfe_comparison} compares CacheFlow with ArcFlow across different NFEs. Reducing NFE from 2 to 1.58 on FLUX.1-dev lowers our score by only 0.64 points, and from 2 to 1.63 on Qwen-Image by only 0.18. ArcFlow shows a substantially steeper decline on both models, demonstrating CacheFlow's superior quality--computation trade-off.

\subsection{Frequency-Band Analysis}

To substantiate our frequency-aware policy, Fig.~\ref{fig:frequency_band_accumulation} visualizes the Haar DWT decomposition. While isolated high-frequency sub-bands (LH, HL, HH) appear primarily residual, the low-frequency component (LL) governs global structure. Progressively adding high frequencies recovers object boundaries, text structures, and fine textures. This functional dichotomy confirms that different bands capture distinct synthesis levels, further underscoring the need to decouple their dynamics during policy distillation.

\section{Conclusion}


We present \textbf{CacheFlow}, a unified acceleration framework for extreme few-step generation. Motivated by asynchronous frequency evolution, it combines frequency-aware policy distillation with a lightweight cache predictor of non-linear cross-step feature dynamics. Joint teacher-trajectory supervision enables end-to-end co-adaptation, reducing both distillation and caching errors. Evaluations on FLUX.1-dev, Qwen-Image, Qwen-Image-Edit, and Qwen-Image-2.1 demonstrate CacheFlow's substantial acceleration while preserving competitive visual fidelity.

\FloatBarrier

{
\small
\expandafter\def\expandafter\UrlBreaks\expandafter{\UrlBreaks\do\a\do\b\do\c\do\d\do\e\do\f\do0\do1\do2\do3\do4\do5\do6\do7\do8\do9}
\bibliographystyle{styles/icml2027}
\bibliography{references}
}

\clearpage
\appendix
\twocolumn[{
\begin{minipage}{\textwidth}
\normalfont\normalsize
\centering
\captionof{table}{\textbf{Detailed training configurations for CacheFlow.}}
\vspace{-5pt}
\label{tab:training_configuration}
\resizebox{\textwidth}{!}{%
    \setlength{\tabcolsep}{6pt}
    \renewcommand{\arraystretch}{0.9}
    \begin{tabular}{lcccc}
        \toprule
        \textbf{Setting} & \textbf{FLUX.1-dev} & \textbf{Qwen-Image} & \textbf{Qwen-Image-Edit} & \textbf{Qwen-Image-2.1} \\
        \midrule
        Student steps & 2 & 2 & 4 & 2 \\
        Intermediate supervision points & 4 & 4 & 4 & 4 \\
        Training steps & 4,000 & 4,000 & 4,000 & 4,000 \\
        Global batch size & 384 & 384 & 384 & 384 \\
        Optimizer & AdamW & AdamW & AdamW & AdamW \\
        $(\beta_1,\beta_2)$ & $(0.9,0.95)$ & $(0.9,0.95)$ & $(0.9,0.95)$ & $(0.9,0.95)$ \\
        Weight decay & 0 & 0 & 0 & 0 \\
        Main learning rate & $10^{-4}$ & $10^{-4}$ & $10^{-4}$ & $10^{-4}$ \\
        Policy-head learning rate & $10^{-5}$ & $10^{-5}$ & $10^{-5}$ & $10^{-5}$ \\
        Cache-MLP learning rate & $10^{-3}\!\rightarrow\!10^{-4}$ & $10^{-3}\!\rightarrow\!10^{-4}$ & $10^{-3}\!\rightarrow\!10^{-4}$ & $10^{-3}\!\rightarrow\!10^{-4}$ \\
        LoRA rank / dropout & 256 / 0.05 & 256 / 0.05 & 256 / 0.05 & 256 / 0.05 \\
        Teacher-ratio decay steps & 2,000 & 1,000 & 1,000 & 1,000 \\
        Guidance scale & 3.5 & 4.0 & 4.0 & 1.0 \\
        Noise shift & 3.2 & 3.2 & 3.2 & Dynamic \\
        \bottomrule
    \end{tabular}%
}

\end{minipage}
\par\vspace{2pt}
}]
\section{Tasks and Evaluation Protocols}
\label{app:protocols}

\subsection{Text-to-Image Generation}

We conduct text-to-image experiments on FLUX.1-dev~\citep{flux2024}, Qwen-Image~\citep{wu2025qwenimagetechnicalreport}, and Qwen-Image-2.1~\citep{qwen_image_21}, generating images at a resolution of 1024$\!\times\!$1024. For evaluation, GenEval~\citep{ghosh2023genevalobjectfocusedframeworkevaluating} contains 553 compositional prompts spanning six tasks: single object, two objects, counting, colors, spatial relations, and color attribution. DPG-Bench~\citep{hu2024ella} contains 1,065 long prompts and evaluates consistency in global scenes, entities, attributes, and relations. OneIG-Bench~\citep{chang2025oneigbenchomnidimensionalnuancedevaluation} uses 695, 200, 1,120, 114, and 225 prompts for five dimensions, respectively. Alignment evaluates prompt following for entities, attributes, and relations. Text combines edit distance, completeness, and word-level accuracy to assess text rendering. Diversity measures variations among repeated generations from the same prompt. Style measures similarity to reference-image styles, while Reasoning evaluates responses to knowledge- and reasoning-intensive prompts. Latencies are measured on NVIDIA H200 GPUs.

\subsection{Image Editing}

We conduct image-editing experiments on Qwen-Image-Edit-2509~\citep{qwen_image_edit} and Qwen-Image-2.1~\citep{qwen_image_21}. For evaluation, the Chinese and English subsets of GEdit~\citep{liu2025step1x} each contain 606 prompts spanning 11 categories, including object editing, background and style transformation, appearance and pose modification, text editing, local-detail editing, and compositional editing. Semantic consistency $G_{\mathrm{SC}}$ measures instruction following, perceptual quality $G_{\mathrm{PQ}}$ evaluates clarity, realism, and artifacts, and the overall editing score $G_{\mathrm O}$ combines the two. ImgEdit-Bench~\citep{ye2025imgedit} contains 737 prompts covering addition, removal, adjustment, replacement, style transfer, background and action modification, compositional editing, and subject extraction. Both benchmarks are evaluated using GPT-4.1. Latencies are measured on NVIDIA H200 GPUs.

\section{Experimental Settings}
\label{app:settings}

CacheFlow is initialized from the corresponding pretrained models and jointly optimizes the frequency-aware policy, LoRA parameters, output heads, and cache predictor under frozen-teacher trajectory supervision. Text-to-image training uses 2.3 million text prompts from $\pi$-Flow~\citep{piflow}, while image-editing training uses 28,255 editing samples from ShareGPT-4o-Image~\citep{chen2025sharegpt4oimg}. Detailed training configurations are provided in Tab.~\ref{tab:training_configuration}.

The cache predictor consists of LayerNorm, a $3072\!\rightarrow\!6144$ linear layer, GELU, a $6144\!\rightarrow\!3072$ linear layer, and a residual connection, with the final layer initialized to zero. The two-step FLUX.1-dev, Qwen-Image, and Qwen-Image-2.1 models use one predictor between the step pair $(1,2)$, while the four-step Qwen-Image-Edit model uses separate predictors for the step pairs $(1,2)$ and $(3,4)$.

\section{Training and Inference Algorithms}
\label{app:algorithms}

Algorithms~\ref{alg:cacheflow_training} and~\ref{alg:cacheflow_inference} summarize the joint training and inference procedures of CacheFlow, respectively.

\newcommand{\algorithmformula}[1]{%
  \begingroup
  \setbox0=\hbox{$#1$}%
  \ifdim\wd0>\linewidth
    \resizebox{\linewidth}{!}{\usebox0}%
  \else
    \usebox0%
  \fi
  \endgroup
}

\begin{algorithm}[!t]
\caption{Joint Training for CacheFlow}
\label{alg:cacheflow_training}
\small
\begin{algorithmic}[1]
\REQUIRE Frozen teacher $\mathbf v_T$, student $G_{\boldsymbol\theta}$, cache predictor $C_{\boldsymbol\phi}$, schedule $\{t_j\}_{j=0}^{J}$, cached interval $[a,b]$, mixing ratio $\lambda$
\STATE Sample $\mathbf x_{t_0}\!\sim\!\mathcal N(\mathbf 0,\mathbf I)$ and condition $\mathbf c$; $\mathcal L_{\mathrm{distill}}\leftarrow0$
\FOR{$k=0,\ldots,J/2-1$}
    \STATE \algorithmformula{j\leftarrow2k}
    \STATE \algorithmformula{(\mathcal P_j,\Delta_j^{a:b})\leftarrow G_{\boldsymbol\theta}(\mathbf x_{t_j},t_j,\mathbf c)}
    \STATE Sample $\mathcal S_j\subset[t_{j+1},t_j]$ and construct $\mathbf x_s$ by \textsc{MixedIntegration}
    \STATE \algorithmformula{\mathcal L_{\mathrm{distill}}\leftarrow\mathcal L_{\mathrm{distill}}     +\sum_{s\in\mathcal S_j}\Bigl\|\mathbf v_{\boldsymbol\theta}(s\mid\mathbf x_{t_j},t_j)     -\mathbf v_T(\mathbf x_s,s)\Bigr\|_2^2}
    \STATE \algorithmformula{\mathbf x_{t_{j+1}}\leftarrow\operatorname{stopgrad}\!\Bigl(\mathbf x_{t_j}     +\int_{t_j }^{t_{j+1}}\mathbf v_{\boldsymbol\theta}(t\mid\mathbf x_{t_j},t_j)\,\mathrm dt\Bigr)}
    \STATE \algorithmformula{\widehat\Delta_{j+1}^{a:b}\leftarrow C_{\boldsymbol\phi}(\Delta_j^{a:b})}
    \STATE \algorithmformula{\mathcal P_{j+1}\leftarrow G_{\boldsymbol\theta}(\mathbf x_{t_{j+1}},t_{j+1},\mathbf c;\widehat\Delta_{j+1}^{a:b})}
    \STATE Sample $\mathcal S_{j+1}\subset[t_{j+2},t_{j+1}]$ and construct $\mathbf x_s$ by \textsc{MixedIntegration}
    \STATE \algorithmformula{\mathcal L_{\mathrm{distill}}\leftarrow\mathcal L_{\mathrm{distill}}     +\sum_{s\in\mathcal S_{j+1}}\Bigl\|\mathbf v_{\boldsymbol\theta}(s\mid\mathbf x_{t_{j+1}},t_{j+1})     -\mathbf v_T(\mathbf x_s,s)\Bigr\|_2^2}
    \STATE \algorithmformula{\mathbf x_{t_{j+2}}\leftarrow\operatorname{stopgrad}\!\Bigl(\mathbf x_{t_{j+1}}     +\int_{t_{j+1} }^{t_{j+2}}\mathbf v_{\boldsymbol\theta}(t\mid\mathbf x_{t_{j+1}},t_{j+1})\,\mathrm dt\Bigr)}
\ENDFOR
\STATE Update $\boldsymbol\theta$ and $\boldsymbol\phi$ using $\nabla_{\boldsymbol\theta,\boldsymbol\phi}\mathcal L_{\mathrm{distill}}$
\end{algorithmic}

\end{algorithm}

\begin{algorithm}[!t]
\caption{Inference with CacheFlow}
\label{alg:cacheflow_inference}
\small
\begin{algorithmic}[1]
\REQUIRE Student $G_{\boldsymbol\theta}$, cache predictor $C_{\boldsymbol\phi}$, condition $\mathbf c$, schedule $\{t_j\}_{j=0}^{J}$, cached interval $[a,b]$
\STATE Sample $\mathbf x_{t_0}\sim\mathcal N(\mathbf 0,\mathbf I)$
\FOR{$j=0,\ldots,J-1$}
    \IF{$j$ is a full-computation step}
        \STATE \algorithmformula{(\mathcal P_j,\Delta_j^{a:b})\leftarrow G_{\boldsymbol\theta}(\mathbf x_{t_j},t_j,\mathbf c)}
    \ELSE
        \STATE \algorithmformula{\widehat\Delta_j^{a:b}\leftarrow C_{\boldsymbol\phi}(\Delta_{j-1}^{a:b})}
        \STATE \algorithmformula{\mathcal P_j\leftarrow G_{\boldsymbol\theta}(\mathbf x_{t_j},t_j,\mathbf c;\widehat\Delta_j^{a:b})}
    \ENDIF
    \STATE \algorithmformula{\mathbf x_{t_{j+1}}\leftarrow\mathbf x_{t_j}     +\int_{t_j}^{t_{j+1}}\mathbf v_{\boldsymbol\theta}(t\mid\mathbf x_{t_j},t_j)\,\mathrm dt}
\ENDFOR
\STATE \textbf{return} $\operatorname{VAE.Dec}(\mathbf x_0)$
\end{algorithmic}
\end{algorithm}

\section{Frequency-Aware Policy Distillation}
\label{app:frequency_details}

Let the spatial-domain velocity be $\mathbf v(t)\in\mathbb R^{C\!\times\! H\!\times\! W}$. The two-dimensional Haar DWT is applied independently to each channel. Its one-dimensional low-pass and high-pass filters are $\boldsymbol\ell=\frac{1}{\sqrt 2}[1,1]$ and $\boldsymbol h=\frac{1}{\sqrt 2}[1,-1]$, respectively. By the separability of the Haar transform, the four two-dimensional analysis kernels are
\begin{equation}
\begin{aligned}
\mathbf K_{LL}&=\boldsymbol\ell^{\mathsf T}\boldsymbol\ell,
&\mathbf K_{LH}&=\boldsymbol\ell^{\mathsf T}\boldsymbol h,\\
\mathbf K_{HL}&=\boldsymbol h^{\mathsf T}\boldsymbol\ell,
&\mathbf K_{HH}&=\boldsymbol h^{\mathsf T}\boldsymbol h.
\end{aligned}
\label{eq:appendix_haar_kernels}
\end{equation}
For $q\in\mathcal Q=\{LL,LH,HL,HH\}$, the frequency-band coefficients are obtained by a stride-2 convolution:
\begin{equation}
\mathbf u_q(t)=\downarrow_2\!\left(\mathbf K_q*\mathbf v(t)\right)
\in\mathbb R^{C\!\times\! H/2\!\times\! W/2}.
\label{eq:appendix_haar_analysis}
\end{equation}
The $LL$ band retains low-frequency responses along both spatial directions and represents global layout and smooth structure. The $LH$ and $HL$ bands retain directional high-frequency variations and describe directional edges, while the $HH$ band responds to high-frequency textures along both directions.

Let $\mathcal W(\mathbf v)=\{\mathbf u_q\}_{q\in\mathcal Q}$ denote the forward transform and $\mathcal W^{-1}$ its inverse. The orthogonality of the Haar basis gives the Parseval identity and perfect-reconstruction property:
\begin{equation}
\|\mathbf v\|_2^2=\textstyle\sum_{q\in\mathcal Q}\|\mathbf u_q\|_2^2,
\quad \mathcal W^{-1}\!\left(\mathcal W(\mathbf v)\right)=\mathbf v.
\label{eq:appendix_haar_properties}
\end{equation}
Each frequency band is therefore modeled in an orthogonal subspace and reconstructed into the spatial-domain velocity. Let the temporal dynamics of band $q$ be $\mathbf u_{\boldsymbol\theta,q}(t)=\mathbf B_q+(t-t_s)\mathbf D_q$. Since the inverse Haar transform is linear, the integral over any subinterval $[t_a,t_b]\subseteq[t_s,t_e]$ is
\begin{equation}
\begin{aligned}
\int_{t_a}^{t_b}\mathbf v_{\boldsymbol\theta}(t)\,\mathrm dt
&=(t_b-t_a)\,\mathcal W^{-1}\!\Bigl\{\\
&\quad\mathbf B_q+\left(\tfrac{t_a+t_b}{2}-t_s\right)\mathbf D_q
\Bigr\}_{q\in\mathcal Q}.
\end{aligned}
\label{eq:appendix_band_integral}
\end{equation}
Each internal substep is then updated by $\mathbf x_{t_b}=\mathbf x_{t_a}+\int_{t_a}^{t_b}\mathbf v_{\boldsymbol\theta}(t)\,\mathrm dt$ and matched to the teacher trajectory.

\section{Additional Experiments}
\label{app:additional_experiments}

\subsection{Visual Comparison with ArcFlow}
\label{app:detail_comparison}

Fig.~\ref{fig:detail_comparison} further shows generated details. Compared with the competitive ArcFlow, CacheFlow presents clearer contours (1$^\text{st}$ row) and finer textures (2$^\text{nd}$ row), further demonstrating that frequency-aware policy distillation more effectively recovers high-frequency image details.

\newsavebox{\cachedintervaltablebox}
\sbox{\cachedintervaltablebox}{%
\begin{minipage}[t]{\columnwidth}
\captionsetup{type=table}
\centering
\captionof{table}{\textbf{Ablation of cached block intervals}.}
\vspace{-5pt}
\label{tab:cached_block_intervals}
\resizebox{\linewidth}{!}{%
\setlength{\tabcolsep}{10pt}
\renewcommand{\arraystretch}{0.8}
\begin{tabular}{lcc}
    \toprule
    \textbf{Cached Blocks} & \textbf{GenEval\textuparrow} & \textbf{DPG-Bench\textuparrow} \\
    \midrule
    \multicolumn{3}{l}{\textbf{FLUX.1-dev}} \\
    \midrule
    6--19 & \textbf{0.66} & \textbf{84.36} \\
    23--36 & 0.64 & 82.17 \\
    40--53 & 0.61 & 80.85 \\
    6--12 $+$ 23--29 & 0.64 & 83.32 \\
    23--29 $+$ 40--46 & 0.62 & 80.92 \\
    \midrule
    \multicolumn{3}{l}{\textbf{Qwen-Image}} \\
    \midrule
    9--23 & \textbf{0.86} & \textbf{88.47} \\
    24--38 & 0.83 & 87.01 \\
    39--53 & 0.82 & 86.42 \\
    9--15 $+$ 24--31 & 0.84 & 87.21 \\
    24--30 $+$ 39--46 & 0.82 & 86.65 \\
    \bottomrule
\end{tabular}%
}

\end{minipage}%
}
\begin{table}[!t]
\centering
\usebox{\cachedintervaltablebox}
\vspace{-5pt}
\end{table}

\begin{table*}[!t]
\begin{minipage}{\textwidth}
\centering
\includegraphics[width=\textwidth]{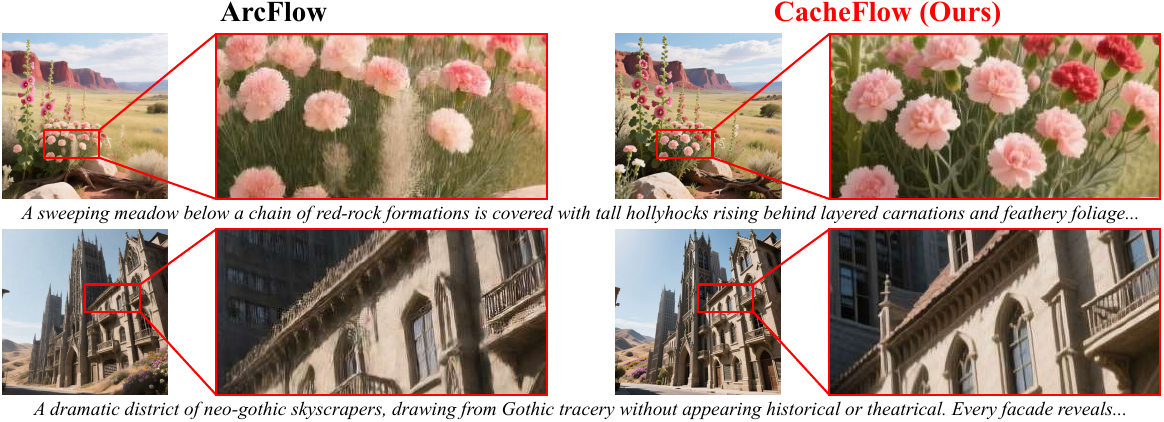}
\vspace{-15pt}
\captionof{figure}{\textbf{Visual comparison with ArcFlow.} CacheFlow produces visibly finer details.}
\label{fig:detail_comparison}
\end{minipage}
\par\vspace{2pt}
\begin{minipage}{\textwidth}
\captionsetup{type=table}
\begingroup
\centering
\captionof{table}{\textbf{Quantitative comparisons on FLUX.1-dev}. \textit{Latency(s)} and \textit{Speed} are measured on the DiT path.}
\vspace{-5pt}
\label{tab:additional_results_flux}
\resizebox{\linewidth}{!}{%
    \setlength{\tabcolsep}{15pt}
    \begin{tabular}{lccccc}
    \toprule
    \multirow{2}{*}{\textbf{Model}} &
    \multicolumn{3}{c}{\textbf{Acceleration}} &
    \multirow{2}{*}{\textbf{GenEval\textuparrow}} &
    \multirow{2}{*}{\textbf{DPG-Bench\textuparrow}} \\
    \cmidrule(lr){2-4}
    & \textbf{NFE\textdownarrow} & \textbf{Latency(s)\textdownarrow} & \textbf{Speed\textuparrow} & & \\
    \midrule
    FLUX.1-dev~\citep{flux2024} & 50 & 9.815 & 1.00$\!\times\!$ & 0.66 & 84.16 \\
    \midrule
    DMD2~\citep{yin2024improved} & 2 & 0.426 & 23.04$\!\times\!$ & 0.57 & 82.24 \\
    TDM~\citep{luo2025tdm} & 2 & 0.427 & 22.96$\!\times\!$ & 0.51 & 80.37 \\
    decoupled-DMD~\citep{liu2025decoupleddmd} & 2 & 0.428 & 22.95$\!\times\!$ & \underline{0.65} & 83.89 \\
    MeanFlow~\citep{geng2025meanflow} & 2 & 0.427 & 22.99$\!\times\!$ & 0.47 & 74.57 \\
    \midrule
    \rowcolor{gray!15}
    \textbf{CacheFlow (w/o Cache)} & 2 & 0.429 & 22.89$\!\times\!$ & \textbf{0.66} & \textbf{84.72} \\
    \midrule
    FastFLUX~\citep{cai2025fastflux} & 1.75 & \underline{0.381} & \underline{25.78}$\!\times\!$ & 0.17 & 44.98 \\
    DisCa~\citep{zou2026discaacceleratingvideodiffusion} & 1.75 & 0.387 & 25.36$\!\times\!$ & 0.49 & 75.64 \\
    \midrule
    \rowcolor{gray!15}
    \textbf{CacheFlow-Medium} & 1.75 & \textbf{0.373} & \textbf{26.34}$\!\times\!$ & \textbf{0.66} & \underline{84.36} \\
    \bottomrule
    \end{tabular}%
}
\endgroup

\end{minipage}
\vspace{-15pt}
\end{table*}

\begin{table}[!t]
\centering
\begingroup
\centering
\captionof{table}{\textbf{Fitting errors comparison.}  $E_v=\mathrm{NMSE}(\hat v,v)$ measures overall velocity error, $E_q=\mathrm{NMSE}(\hat v_q,v_q)$ and $E_q^{\Delta}=\mathrm{NMSE}(\Delta\hat v_q,\Delta v_q)$ measure bandwise velocity error and velocity-change error relative to the interval start.}
\vspace{-5pt}
\label{tab:velocity_fitting_errors}
\small
\resizebox{\linewidth}{!}{%
\setlength{\tabcolsep}{6pt}
\begin{tabular}{lccccc}
\toprule
\textbf{Method} & $E_v\downarrow$ & $E_L\downarrow$ & $E_H\downarrow$ & $E_L^{\Delta}\downarrow$ & $E_H^{\Delta}\downarrow$ \\
\midrule
Linear & 0.266 & 0.312 & 0.180 & 0.891 & 0.907 \\
\rowcolor{gray!15}
\textbf{Ours} & \textbf{0.135} & \textbf{0.165} & \textbf{0.078} & \textbf{0.785} & \textbf{0.667} \\
\bottomrule
\end{tabular}%
}
\endgroup

\vspace{-5pt}
\end{table}

\subsection{Cached Block Intervals}
We further investigate the effect of different cached block intervals on generation quality. All experiments use the two-step FLUX.1-dev and Qwen-Image models with fixed cache predictors, training configurations, numbers of cached blocks, and an NFE of 1.75. For each model, we compare five cache settings: three contiguous intervals located in the early, middle, and late blocks, and two mixed intervals with the same total number of cached blocks.

As shown in Tab.~\ref{tab:cached_block_intervals}, caching the early-block interval yields the best generation quality, while the middle- and late-block intervals cause larger performance drops. The mixed intervals exhibit the same trend. These results indicate that early blocks are more suitable for cross-step reuse. We therefore select blocks 6--19 for FLUX.1-dev and blocks 9--23 for Qwen-Image in the 1.75-NFE configuration. Other NFE configurations extend the cached range following the same principle.

\subsection{Comparisons with Additional Acceleration Methods}
\label{app:additional_acceleration_comparisons}

Tab.~\ref{tab:additional_results_flux} compares CacheFlow with DMD2~\citep{yin2024improved}, TDM~\citep{luo2025tdm}, decoupled-DMD~\citep{liu2025decoupleddmd}, MeanFlow~\citep{geng2025meanflow}, FastFLUX~\citep{cai2025fastflux}, and DisCa~\citep{zou2026discaacceleratingvideodiffusion} on FLUX.1-dev. At 2 NFE, DMD2 and MeanFlow incur drops of 13.6\%/2.3\% and 28.8\%/11.4\% on GenEval/DPG-Bench, respectively. Block replacement FastFLUX and stagewise cache training DisCa incur drops of 74.2\%/46.6\% and 25.8\%/10.1\%, respectively.

\subsection{Velocity Fitting Errors}
\label{app:velocity_fitting_errors}
Tab.~\ref{tab:velocity_fitting_errors} further shows that our Haar-domain policy achieves lower overall and bandwise velocity errors, yielding a more accurate approximation of the teacher trajectory.

\FloatBarrier

\section{More Visualization Results}
\label{app:more_visualization_results}

\begin{figure*}[!t]
\centering
\includegraphics[width=\textwidth,height=0.9\textheight,keepaspectratio]{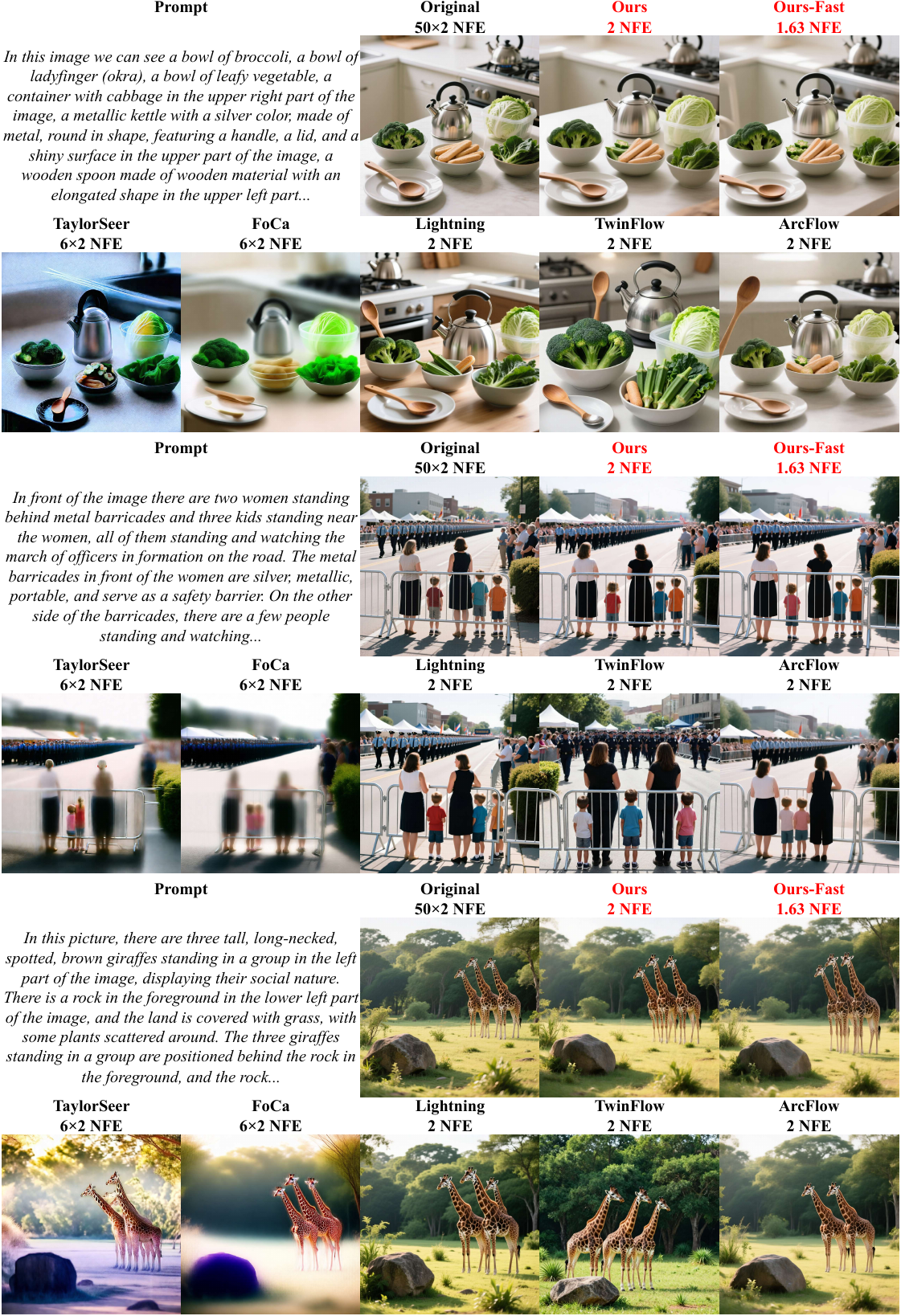}
\vspace{0pt}
\caption{\textbf{Additional visualization results for text-to-image generation.}}
\label{fig:additional_t2i_results_1}
\vspace{-15pt}
\end{figure*}

\begin{figure*}[!t]
    \centering
    \includegraphics[width=\textwidth,height=0.9\textheight,keepaspectratio]{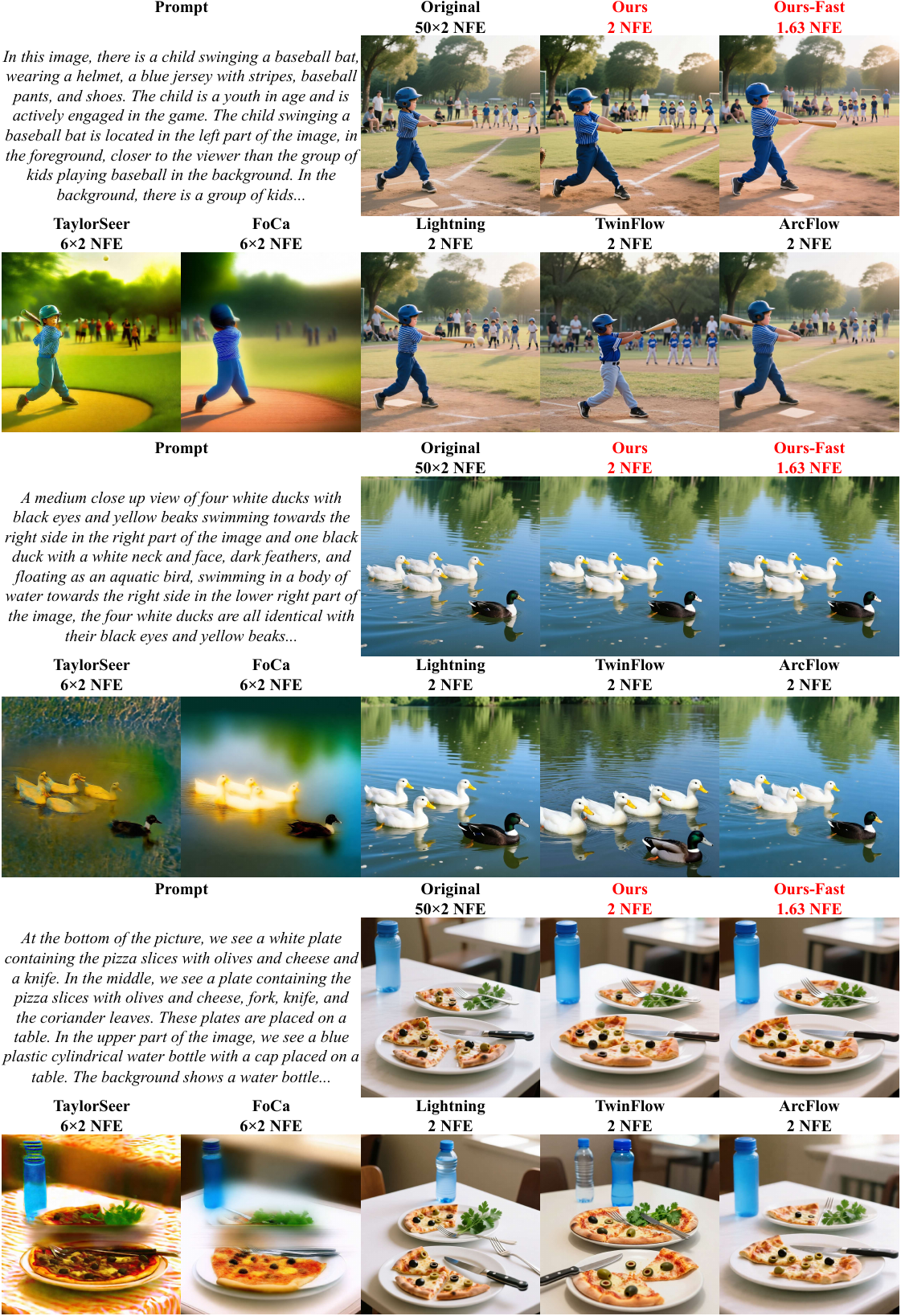}
\vspace{0pt}
    \caption{\textbf{Additional visualization results for text-to-image generation.}}
    \label{fig:additional_t2i_results_2}
\vspace{-15pt}
\end{figure*}

\begin{figure*}[!t]
    \centering
    \includegraphics[width=\textwidth,height=0.9\textheight,keepaspectratio]{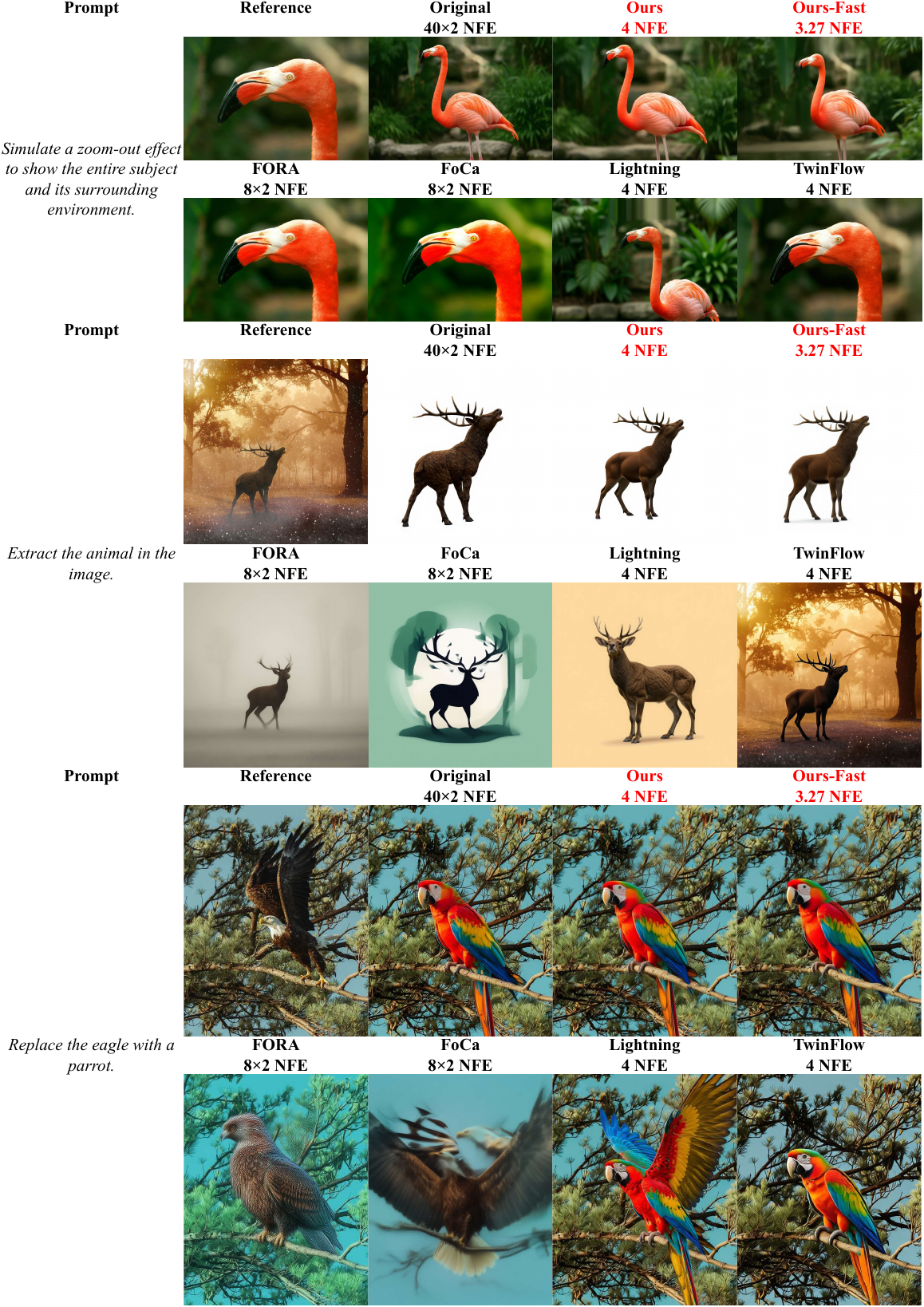}
\vspace{0pt}
    \caption{\textbf{Additional visualization results for image editing.}}
    \label{fig:additional_edit_results_1}
\vspace{-15pt}
\end{figure*}

\begin{figure*}[!t]
    \centering
    \includegraphics[width=\textwidth,height=0.9\textheight,keepaspectratio]{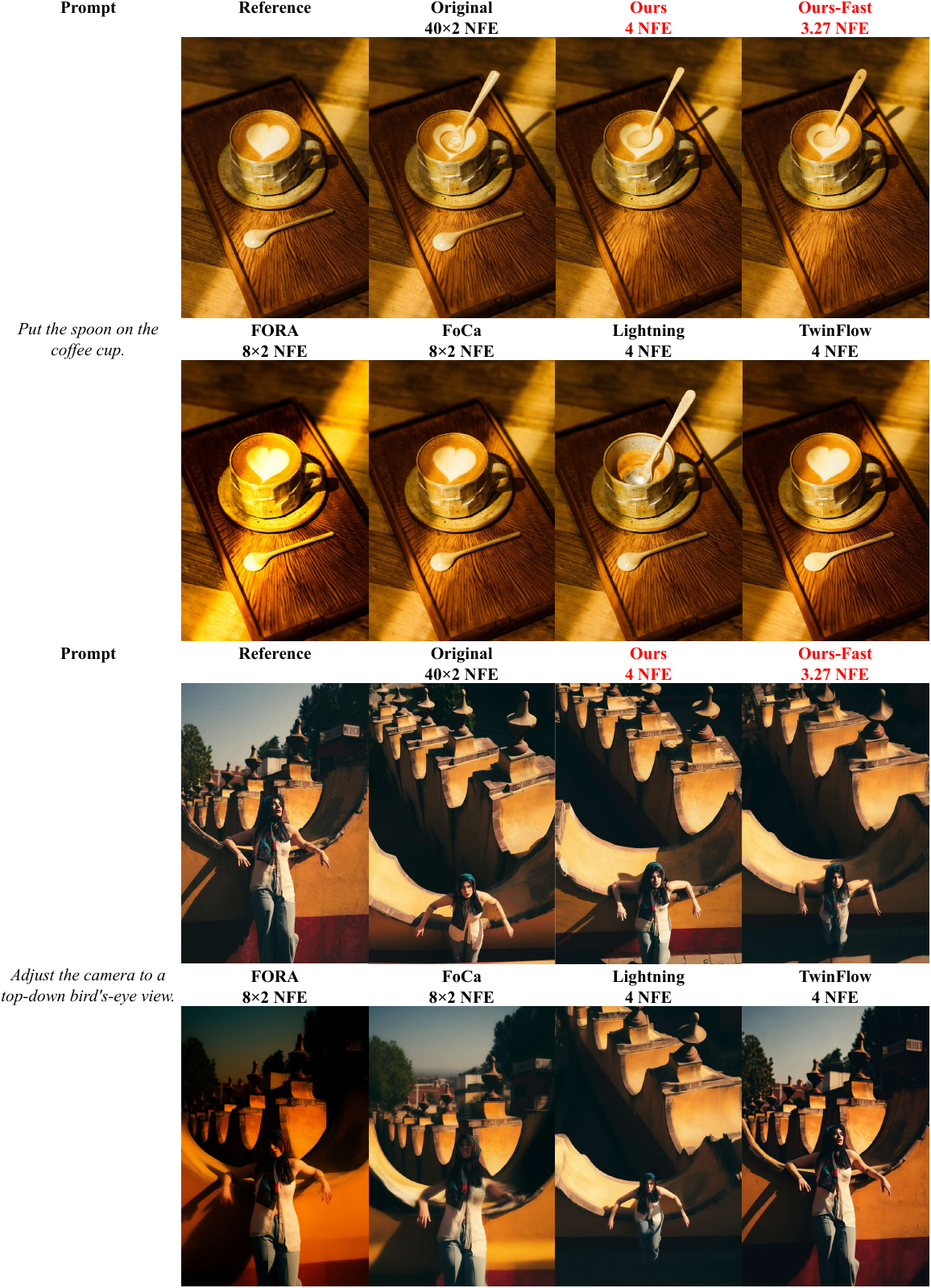}
\vspace{0pt}
    \caption{\textbf{Additional visualization results for image editing.}}
    \label{fig:additional_edit_results_2}
\vspace{-15pt}
\end{figure*}

\begin{figure*}[!t]
    \centering
    \includegraphics[width=\textwidth,height=0.9\textheight,keepaspectratio]{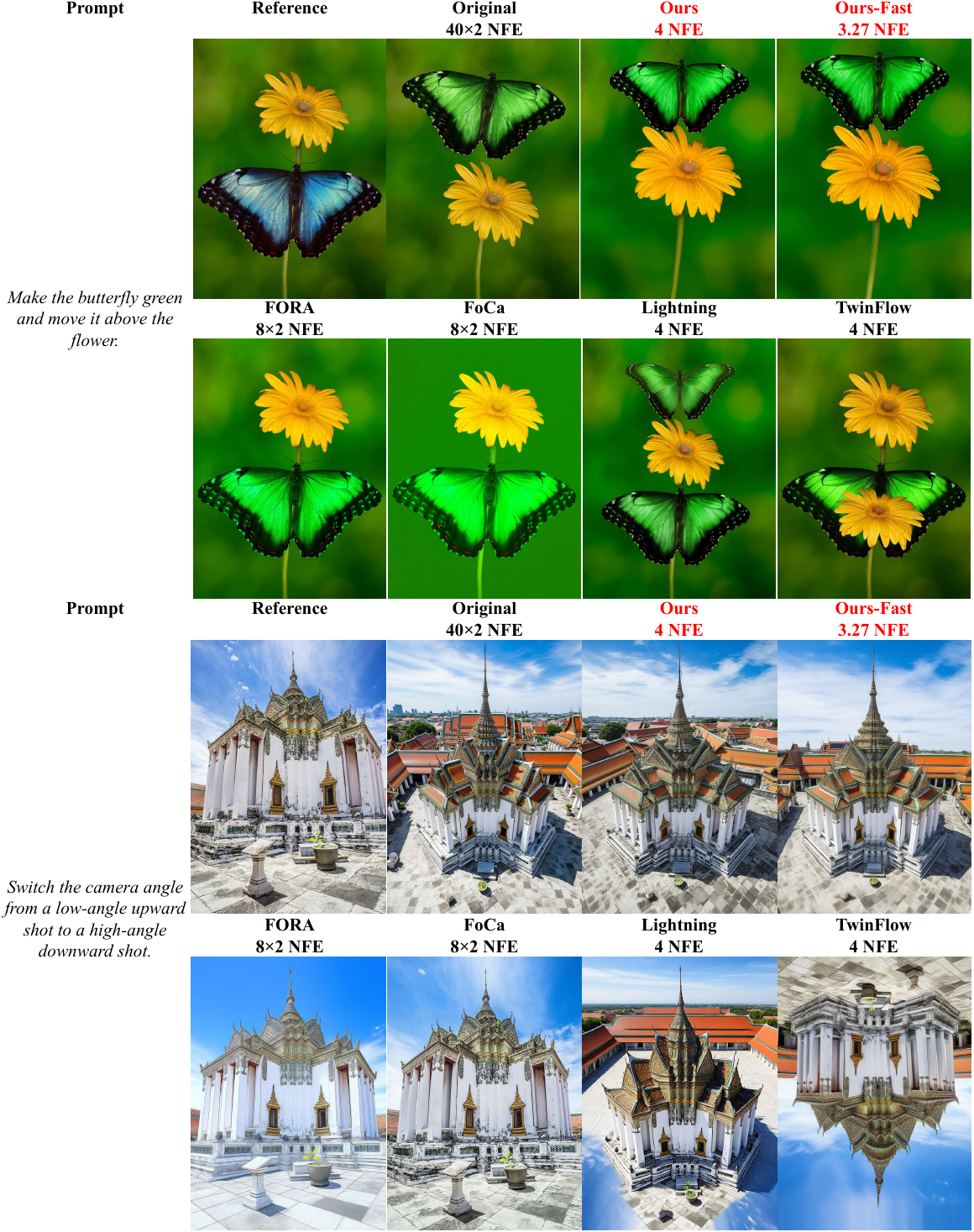}
\vspace{0pt}
    \caption{\textbf{Additional visualization results for image editing.}}
    \label{fig:additional_edit_results_3}
\vspace{-15pt}
\end{figure*}

In this section, we provide additional visualization examples for text-to-image generation and image editing to further demonstrate that CacheFlow achieves higher generation and editing quality than previous acceleration methods, as shown in Fig.~\ref{fig:additional_t2i_results_1}--\ref{fig:additional_edit_results_3}.

\clearpage
\clearpage

\clearpage

\clearpage

\clearpage

\clearpage

\end{document}